\documentclass[10pt,twocolumn,letterpaper]{article}

\usepackage[pagenumbers]{floorscape}
\usepackage{placeins}
\usepackage{pdfpages}
\definecolor{cvprblue}{rgb}{0.21,0.49,0.74}
\usepackage[breaklinks,colorlinks,allcolors=cvprblue]{hyperref}
\hypersetup{pdftitle={FloorScape: Rich and Faithful 3D Indoor Scene Generation from Floorplans},pdfauthor={Liewen Liao, Luchao Wang, Yaohua Tang, Zhi Chen, Yaoming Wang, Jin Li, Wei Lin, Songan Zhang},pdfsubject={Preprint}}
\title{FloorScape: Rich and Faithful 3D Indoor Scene Generation from Floorplans}
\author{Liewen Liao\textsuperscript{1}\qquad Luchao Wang\textsuperscript{2}\qquad Yaohua Tang\textsuperscript{2}\qquad Zhi Chen\textsuperscript{2}\\[3pt]
Yaoming Wang\textsuperscript{3}\qquad Jin Li\textsuperscript{2}\qquad Wei Lin\textsuperscript{2}\qquad Songan Zhang\textsuperscript{1,*}\\[4pt]
{\normalsize \textsuperscript{1}Shanghai Jiao Tong University\qquad \textsuperscript{2}Moore Threads\qquad \textsuperscript{3}East China Normal University}\\[2pt]
{\small \textsuperscript{*}Corresponding author\quad\href{mailto:songanz@sjtu.edu.cn}{\texttt{songanz@sjtu.edu.cn}}}}

\makeatletter
\g@addto@macro\@maketitle{%
    \noindent\begin{minipage}{\textwidth}
        \captionsetup{type=figure}
        \centering
        \includegraphics[width=\linewidth]{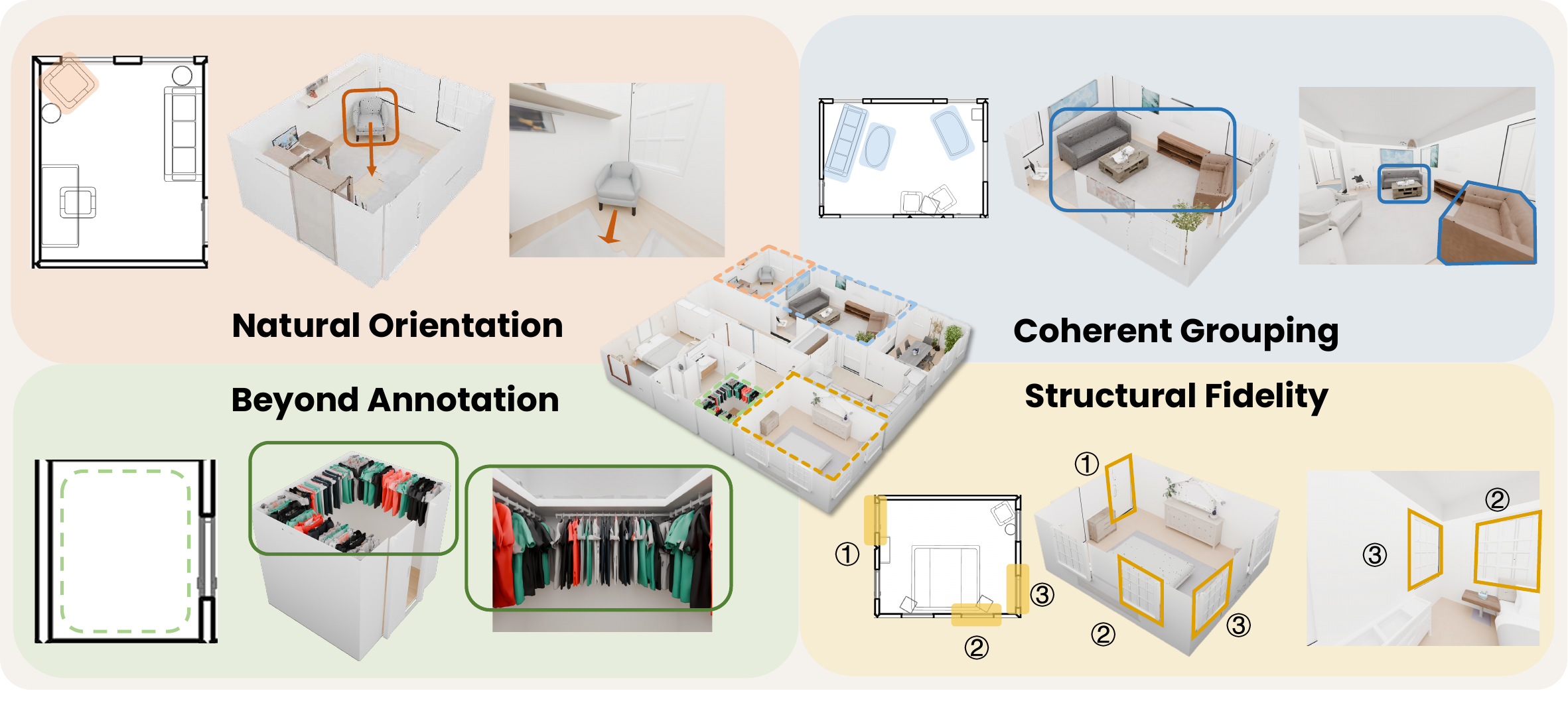}
        \caption{\textbf{FloorScape} generates photorealistic 3D interiors that respect layout anchors while adding rich contextual details. It preserves door and window positions, infers natural chair orientations from symmetric symbols, forms coherent furniture groups with accessories, and fills an unannotated closet with clothing. Regions of different types are generated by a single shared model.}
        \label{fig:demonstration}
    \end{minipage}\par
    \vspace{12pt}
}
\makeatother
\begin{document}
\raggedbottom
\maketitle
\begin{abstract}
Generating 3D indoor scenes from floorplans has potential applications in interior design and embodied simulation. A faithful scene must follow the specified layout while also filling the space with rich, realistic contextual details. Existing approaches struggle to achieve both. Decomposition-based methods, which predict a layout and then generate or retrieve assets to place in it, yield sparse scenes with limited contextual details, while holistic methods, which generate entire scenes directly, struggle to follow complex layouts. A floorplan is only a partial specification of a scene: it specifies the spatial arrangement of annotated architectural elements and furniture, termed \emph{layout anchors}, while leaving \emph{contextual details}---surface textures and additional objects---unspecified. These details are central to scene richness and realism, with additional objects varying in number, category, and arrangement. Such content resists explicit enumeration yet follows strong regularities in real data, and is therefore more naturally modeled as a conditional distribution than determined through explicit decisions. This view motivates FloorScape, which formulates floorplan-to-scene generation as conditional 3D generation: a single model learns the distribution of complete 3D scenes given a floorplan, synthesizing layout anchors and contextual details together, while the known top-down correspondence between floorplan and 3D space is built into the conditioning by spatially aligning floorplan features with the generative representation, grounding generation in the specified layout. Experiments demonstrate improved visual quality and richer contextual details, with stronger layout adherence than prior floorplan-conditioned holistic methods.
\end{abstract}

\section{Introduction}
\label{sec:intro}

Generating 3D indoor scenes has potential applications in AR/VR, animation, and embodied simulation, with floorplans offering an intuitive way to specify the desired spatial layout.
We refer to the architectural elements and furniture items specified by a floorplan as \emph{layout anchors}.
Preserving their specified spatial arrangement allows the generated scene to reflect the user's spatial design.
However, floorplans typically leave \emph{contextual details}, including additional furniture, decorative objects, and surface textures, unspecified, even though these details are essential to the richness and realism of a scene.
Synthesizing rich, contextually appropriate details while adhering closely to the specified layout is therefore a central challenge in floorplan-conditioned scene generation.

The difficulty is partly rooted in how existing methods organize scene construction.
Decomposition-based methods predict object layouts and construct scenes by placing individually generated or retrieved assets at the predicted positions~\cite{tang2024diffuscene,hu2026midiffusion,zhang2024scenewiz3d,zhou2024gala3d}.
Although this decomposition supports layout adherence, these methods typically focus on explicitly represented objects and produce sparse scenes with limited contextual details~\cite{yang2024physcene}.
Bounding boxes also approximate object geometry only coarsely; discrepancies between these proxies and the final geometry, together with placement errors, can lead to interpenetration and unnatural local arrangements.
Retrieval-based variants are further constrained in geometric and appearance diversity by their reliance on existing asset libraries~\cite{hu2026midiffusion,tang2024diffuscene,sun2026semlayoutdiff}.
Holistic methods synthesize scenes without explicit object-level decomposition, learning detailed content in relation to its surroundings~\cite{bahmani2023cc3d,chen2025housecrafter,ju2024diffindscene}.
While these methods produce richer scenes, they adhere less reliably to the specified layout and may alter boundaries or omit parts of the intended arrangement.
These contrasting limitations reveal a trade-off between layout adherence and scene richness.
Moreover, several existing approaches use models specialized to a single region type and require separate model weights to support different types~\cite{tang2024diffuscene,hu2026midiffusion}.
This complicates generation across the functionally diverse regions of a home, including kitchens, bathrooms, and offices.

To address this trade-off, we reconsider how scene content is represented and how floorplan constraints guide its generation.
Additional objects within these contextual details vary in number, type, and arrangement.
Modeling them as separate assets introduces a complex combinatorial problem of selecting and arranging individual instances.
Jointly modeling layout anchors and contextual details in a unified 3D representation allows these configurations to be learned implicitly from scene context.
Floorplan coordinates provide a direct mapping to vertical columns in 3D space.
Fixing this horizontal correspondence removes the need to infer it from data, allowing the generator to learn detailed 3D content under explicit spatial constraints.

We propose \textbf{FloorScape}, a conditional 3D generative framework that synthesizes rich, realistic indoor scenes from floorplans (Fig.~\ref{fig:demonstration}).
Our conditional flow model jointly generates layout anchors and contextual details in a unified 3D latent space, without separate object-level layout prediction or asset assembly.
We introduce complementary dual-modal conditioning on textual region semantics and floorplan layouts.
Text specifies region function, enabling a shared model to exploit common 3D generative priors across diverse region types throughout a house.
Floorplan features are aligned with 3D scene features at matching horizontal coordinates, guiding generation to adhere closely to the specified layout.
Anisotropic normalization further separates horizontal and vertical scaling to preserve vertical detail within a fixed-resolution representation.

Our contributions are as follows:
\begin{itemize}
    \item We formulate floorplan-conditioned scene generation as joint conditional modeling of layout anchors and contextual details in a native 3D latent space, enabling rich scene completion under spatial layout constraints.
    \item We introduce spatially aligned floorplan conditioning that fixes horizontal 2D-to-3D correspondence and complements global textual guidance, improving layout adherence and visual quality.
    \item We enable a single shared model to generate diverse functional region types, with anisotropic normalization preserving vertical detail across varied region sizes and proportions.
\end{itemize}

\begin{figure*}[t]
    \centering
    \includegraphics[width=\textwidth]{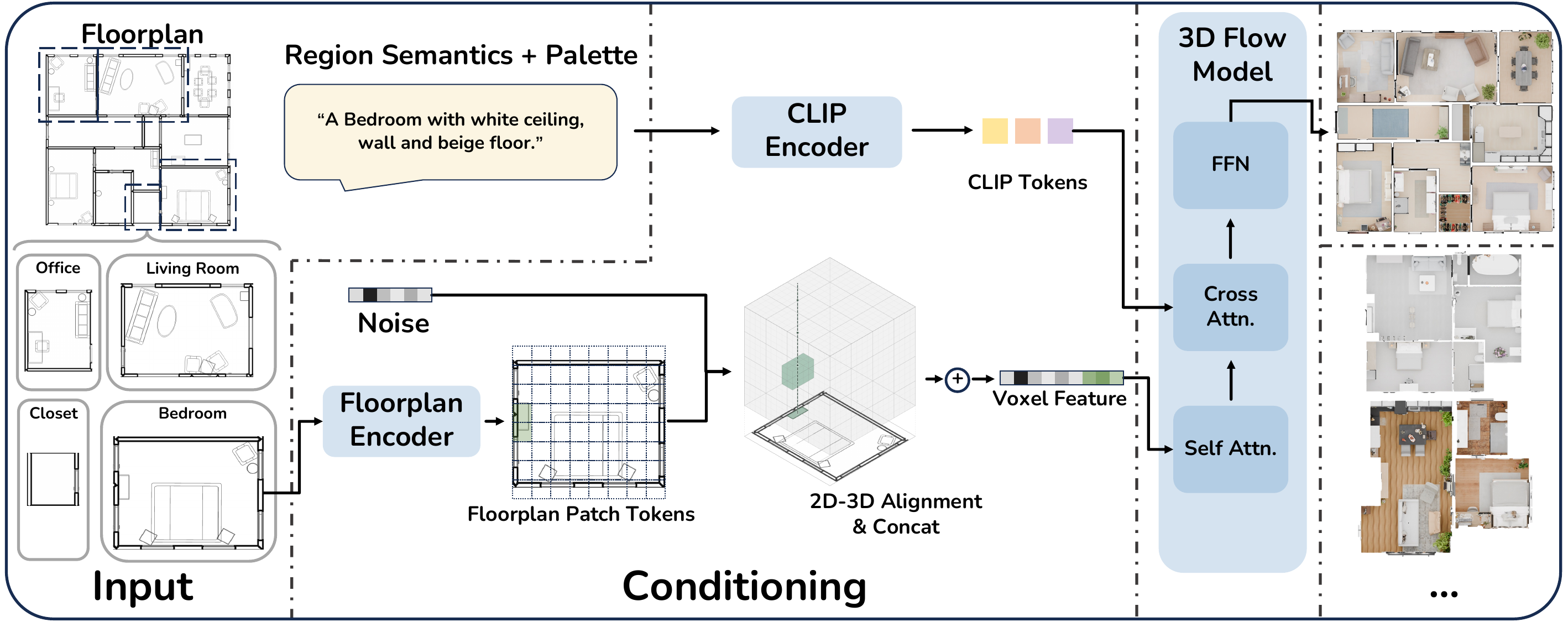}
    \caption{\textbf{FloorScape} couples spatial alignment with global semantic guidance. Below, floorplan features align with 3D latents at matching horizontal coordinates; the green patch and column mark this fixed correspondence. Above, text cross-attention guides region function and appearance. A shared 3D flow model preserves layout anchors while generating contextual details across region types.}
    \label{fig:method_overview}
\end{figure*}

\section{Related works}
\label{sec:related_work}

\subsection{Conditional 3D generation}

Conditional 3D generation synthesizes assets from text, images, or geometric constraints.
Text-conditioned approaches either optimize 3D representations using pretrained text-to-image diffusion priors~\cite{poole2023dreamfusion,lin2023magic3d}, or learn conditional generative models directly in 3D latent spaces~\cite{jun2023shape,zhang2024clay}.
3DTopia-XL~\cite{chen2025_3dtopiaxl} uses latent primitive diffusion to generate shape, albedo, and materials from text or images.

Image-conditioned generation also benefits from advances in reconstruction and structured representations.
MS3D~\cite{luo2025ms3d} progressively reconstructs geometry and texture with hierarchical structured latents and multi-scale image features, supporting text-to-3D through generated multi-view images.
TRELLIS~\cite{xiang2025trellis} supports text- and image-conditioned asset generation in a sparse latent representation, while TRELLIS.2~\cite{xiang2025trellis2} learns compact native latents for image-conditioned geometry and material synthesis.
SDFusion~\cite{cheng2023sdfusion} supports partial-shape completion, while CLAY~\cite{zhang2024clay} incorporates spatial controls such as bounding boxes and point clouds.

\subsection{3D scene generation}

\paragraph{Decomposition-based methods.}
Many methods predict object categories and bounding-box layouts, then retrieve and place assets from an asset library, using autoregressive or diffusion models~\cite{wang2021sceneformer,paschalidou2021atiss,tang2024diffuscene,hu2026midiffusion,yang2024physcene} or language-guided planning~\cite{feng2023layoutgpt,yang2024holodeck,lin2024instructscene}.
Within this paradigm, SemLayoutDiff~\cite{sun2026semlayoutdiff} generates architecture-conditioned semantic maps before predicting instance attributes, while ReSpace~\cite{bucher2025respace} applies autoregressive language modeling and preference alignment to structured room boundaries and object attributes.
Other approaches generate object geometry through compositional optimization~\cite{zhang2024scenewiz3d,zhou2024gala3d} or multi-instance diffusion~\cite{huang2025midi}, expanding content diversity while retaining explicit instance representations.

\paragraph{Holistic methods.}
GSN~\cite{devries2021gsn} locally conditions radiance fields with a learned 2D latent grid.
CC3D~\cite{bahmani2023cc3d} extrudes layout features for radiance-field generation.
HouseCrafter~\cite{chen2025housecrafter} conditions RGB-D generation on floorplan intersections along camera rays, accounting for wall occlusions; Text2Room~\cite{hollein2023text2room} reconstructs scenes by fusing generated views and depth.
Native 3D approaches generate scenes through hierarchical diffusion and TSDF fusion~\cite{ju2024diffindscene}, semantic proxies~\cite{bokhovkin2025scenefactor}, or overlapping blocks~\cite{wu2024blockfusion}.
WorldGrow~\cite{li2026worldgrow} adapts TRELLIS to scene blocks, using 3D inpainting and coarse-to-fine refinement for unbounded textured generation.

FloorScape pairs aligned floorplan features with text guidance in pretrained native 3D flows, jointly generating scene geometry and PBR materials.

\section{Methodology}
\label{sec:methodology}

\subsection{Preliminaries}
\label{sec:method_preliminaries}

Following TRELLIS.2~\cite{xiang2025trellis2}, we formulate conditional 3D generation as learning conditional distributions over spatially structured latents.
Its O-Voxel representation encodes geometry and physically based rendering (PBR) material attributes on a sparse voxel grid.
Separate sparse compression variational autoencoders (VAEs) map geometry and materials into compact, spatially structured latent spaces.

Generation proceeds through three stages: sparse structure, shape, and material generation.
The first predicts active voxel locations, the second generates shape latents on this support, and the third generates material latents conditioned on the shape latents.
Each stage employs a flow-matching Transformer to transform Gaussian noise into the corresponding latent representation.
The latent decoders recover geometry and material attributes, yielding a textured 3D asset.

The Transformers incorporate conditioning tokens $\mathbf C$ through cross-attention.
At a 3D grid location $\mathbf q$, the hidden feature $\mathbf h(\mathbf q)$ receives the update
\begin{equation}
\label{eq:pretrained_cross_attention}
\mathbf h(\mathbf q)
\leftarrow\mathbf h(\mathbf q)
+\operatorname{CrossAttn}\!\left(\mathbf h(\mathbf q),\mathbf C\right).
\end{equation}
Here, $\mathbf h(\mathbf q)$ supplies the query, $\mathbf C$ supplies the keys and values, and $\leftarrow$ denotes a feature update.

\subsection{Unified scene generation}
\label{sec:method_formulation}

Given an annotated floorplan, our goal is to synthesize a textured 3D indoor scene with close layout adherence and rich contextual details.
\textbf{Layout anchors} are scene elements whose spatial extents or placements are specified by the floorplan, including walls, doors, windows, and principal furniture items.
\textbf{Layout adherence} requires preserving architectural boundaries and the specified positions, orientations, and horizontal extents of layout anchors.
\textbf{Contextual details} comprise content left unspecified by the floorplan, including decorative accessories, additional furniture, and surface textures; generating them in contextually appropriate arrangements and styles provides \textbf{scene richness}.

Given a floorplan $F$ and a text description $T$ specifying functional semantics and optional appearance preferences, we model layout anchors $\mathcal{A}$ and contextual details $\mathcal{D}$ through the joint conditional distribution
\begin{equation}
\label{eq:conditional_generation}
(\mathcal{A},\mathcal{D})
\sim p_\theta(\mathcal{A},\mathcal{D}\mid F,T).
\end{equation}
We represent both types of content jointly in a structured 3D latent $\mathbf z(\mathcal{A},\mathcal{D})$, abbreviated as $\mathbf z$ below.
This unified representation allows the model to learn their arrangements and appearances together without explicit object-level layout prediction or asset assembly.

A rule-based algorithm partitions the house floorplan into functional regions, balancing coherent scene context with the spatial resolution needed for detailed generation.
As illustrated in Fig.~\ref{fig:method_overview}, a shared model generates each region $r$ from its floorplan $F_r$ and text description $T_r$, using the multimodal conditioning in \cref{sec:method_generation}.
Each region is generated in a normalized frame (\cref{sec:method_normalization}), mapped back to scene coordinates, and directly combined with the other regions.

\subsection{Multimodal conditional generation}
\label{sec:method_generation}

We realize the joint distribution in \cref{eq:conditional_generation} with a conditional flow that transforms noise into the scene latent $\mathbf z$ under floorplan and text guidance.
We denote its latent state at time $t$ by $\mathbf z_t$.

Floorplans and text describe a scene at complementary levels: a floorplan specifies spatial arrangements in direct correspondence with the horizontal plane, while text conveys the intended function and overall appearance of the space.
This distinction allows spatial constraints to be grounded at known locations and semantic guidance to shape content across the scene.
We therefore align floorplan features with 3D latent locations and provide text guidance through cross-attention, preserving explicit spatial correspondence while learning how global semantics inform local content.

\paragraph{Spatially aligned floorplan conditioning.}
The floorplan encoder $\Phi$ maps the floorplan $F$ to a feature map aligned with the horizontal coordinates of the 3D latent grid.
For a latent location $\mathbf q=(x,y,z)$ in the shared normalized frame, we define the spatial condition as
\begin{equation}
\label{eq:spatial_condition}
\mathbf C_F(\mathbf q)
=\Phi(F)\bigl[\pi_{xy}(\mathbf q)\bigr],
\end{equation}
where $\pi_{xy}(\mathbf q)=(x,y)$ selects the corresponding horizontal position.
This projection fixes the horizontal correspondence and broadcasts each floorplan feature along its vertical column, independently of camera pose or visibility.
The generator thus receives this correspondence explicitly rather than learning it through cross-attention.
3D rotary positional encoding (RoPE) distinguishes heights within each column, enabling the generator to learn height-dependent geometry and appearance.

Motivated by the input-conditioning design of InstructPix2Pix~\cite{brooks2023instructpix2pix}, we fuse the spatial condition with the current scene latent through learned input projections to initialize the generator's hidden scene features $\mathbf h$:
\begin{equation}
\label{eq:floorplan_conditioning}
\mathbf h(\mathbf q)
\leftarrow\operatorname{Proj}_z\!\left(\mathbf z_t(\mathbf q)\right)
+\operatorname{Proj}_F\!\left(\mathbf C_F(\mathbf q)\right).
\end{equation}
Here, $\operatorname{Proj}_z$ and $\operatorname{Proj}_F$ map scene latents and floorplan features into a common hidden feature space.

\begin{table*}[t]
    \centering
    \caption{Rendering quality on HSSD; MMD and CLIP are scaled by 100. Best scores are bold. $\dagger$: evaluated asset-retrieval pipelines conditioned on valid-region masks. Dashes: unavailable room-type checkpoints.}
    \label{tab:main_comparison}
    \small
    \setlength{\tabcolsep}{3pt}
    \renewcommand{\arraystretch}{1.15}
    \begin{tabular*}{\textwidth}{@{\extracolsep{\fill}}l*{12}{c}@{}}
        \toprule
        & \multicolumn{3}{c}{Overall}
        & \multicolumn{3}{c}{Living room}
        & \multicolumn{3}{c}{Bedroom}
        & \multicolumn{3}{c}{Dining room} \\
        \cmidrule(lr){2-4}\cmidrule(lr){5-7}\cmidrule(lr){8-10}\cmidrule(l){11-13}
        Method
        & FID $\downarrow$ & MMD $\downarrow$ & CLIP $\uparrow$
        & FID $\downarrow$ & MMD $\downarrow$ & CLIP $\uparrow$
        & FID $\downarrow$ & MMD $\downarrow$ & CLIP $\uparrow$
        & FID $\downarrow$ & MMD $\downarrow$ & CLIP $\uparrow$ \\
        \midrule
        ReSpace$^{\dagger}$~\cite{bucher2025respace}
        & 33.98 & 15.93 & 21.98
        & 106.49 & 23.99 & \textbf{21.06}
        & 53.76 & 19.67 & 22.80
        & 133.65 & 24.10 & 20.94 \\
        SemLayoutDiff$^{\dagger}$~\cite{sun2026semlayoutdiff}
        & 56.65 & 20.23 & 18.58
        & 120.63 & 24.78 & 17.01
        & 72.81 & 23.25 & 20.31
        & 167.49 & 29.39 & 17.14 \\
        MiDiffusion$^{\dagger}$~\cite{hu2026midiffusion}
        & 56.21 & 18.90 & 19.86
        & 112.05 & 23.21 & 20.74
        & 58.86 & 19.33 & 22.37
        & 146.35 & 24.07 & \textbf{21.38} \\
        PhyScene$^{\dagger}$~\cite{yang2024physcene}
        & 78.52 & 24.74 & 20.34
        & 142.18 & 31.12 & 19.35
        & \textemdash & \textemdash & \textemdash
        & \textemdash & \textemdash & \textemdash \\
        DiffuScene$^{\dagger}$~\cite{tang2024diffuscene}
        & 51.25 & 19.35 & 20.24
        & 134.91 & 29.49 & 20.28
        & 66.70 & 22.69 & 22.41
        & 147.76 & 28.31 & 19.24 \\
        \midrule
        HouseCrafter~\cite{chen2025housecrafter}
        & 252.09 & 51.85 & 12.26
        & 343.32 & 61.27 & 9.13
        & 303.29 & 60.76 & 10.49
        & 331.59 & 57.23 & 8.73 \\
        CC3D~\cite{bahmani2023cc3d}
        & 157.15 & 39.57 & 16.15
        & 236.83 & 45.88 & 14.95
        & 158.35 & 41.33 & 19.23
        & \textemdash & \textemdash & \textemdash \\
        WorldGrow~\cite{li2026worldgrow}
        & 55.79 & 19.34 & 18.33
        & 151.46 & 30.54 & 15.47
        & 88.80 & 26.44 & 17.72
        & 176.80 & 30.68 & 16.13 \\
        \midrule
        FloorScape (Ours)
        & \textbf{21.02} & \textbf{11.91} & \textbf{22.80}
        & \textbf{88.29} & \textbf{18.13} & 20.86
        & \textbf{37.56} & \textbf{15.31} & \textbf{22.89}
        & \textbf{104.24} & \textbf{15.23} & 21.01 \\
        \bottomrule
    \end{tabular*}
\end{table*}

\paragraph{Textual semantic conditioning.}
Text cross-attention learns how region function and appearance preferences guide local content, complementing the explicit spatial guidance from the floorplan. Region semantics guide the shared model to generate contextual details suited to each region’s function, while appearance preferences steer the overall visual style.
We map embeddings from the text encoder $E_T$ into the pretrained conditioning space through a learned cross-modal adapter $\Psi$.
Instantiating the cross-attention update in \cref{eq:pretrained_cross_attention} with the resulting text tokens gives
\begin{equation}
\label{eq:text_conditioning}
\begin{aligned}
\mathbf C_T
&=\Psi\!\left(E_T(T)\right),\\
\mathbf h(\mathbf q)
&\leftarrow\mathbf h(\mathbf q)
+\operatorname{CrossAttn}\!\left(\mathbf h(\mathbf q),\mathbf C_T\right).
\end{aligned}
\end{equation}
This semantic update acts on scene features already conditioned on the floorplan, allowing textual guidance to complement the spatially aligned condition.

\paragraph{Conditional scene flow.}
We condition all three generation stages on $\mathbf C_F$ and $\mathbf C_T$.
We initialize $\operatorname{Proj}_z$ from the pretrained model and $\operatorname{Proj}_F$ to zero, so the spatial branch begins with zero contribution and learns floorplan guidance during finetuning.
For each generation stage, we learn the conditional velocity field $v_\theta$ through the flow-matching objective
\begin{equation}
\label{eq:conditional_flow}
\mathcal L_{\mathrm{flow}}
=\mathbb E\bigl\|
v_\theta(\mathbf z_t,t;\mathbf C_F,\mathbf C_T)
-\mathbf u_t
\bigr\|_2^2,
\end{equation}
where $\mathbf u_t$ is the target velocity under the pretrained model's flow-matching path, and the expectation is over training scenes, time, and noise.
We finetune the flow models together with the conditioning projections and text adapter while keeping the floorplan encoder fixed, using the same model weights across region types.

\subsection{Anisotropic region normalization}
\label{sec:method_normalization}

Indoor scenes exhibit a pronounced imbalance between horizontal and vertical extents.
Isotropic normalization can therefore overcompress vertical structures in a fixed-resolution representation.
To preserve vertical detail, we adopt anisotropic normalization, scaling the horizontal plane and height independently.

For region $r$, let $L_r$ denote the side length of its padded horizontal bounding square and $H$ a fixed vertical range shared across regions.
We normalize scene coordinates as
\begin{equation}
\label{eq:anisotropic_normalization}
\widetilde{\mathbf p}
=\operatorname{diag}(L_r^{-1},L_r^{-1},H^{-1})(\mathbf p-\mathbf b_r),
\end{equation}
where $\mathbf b_r$ centers the region horizontally and sets the vertical origin relative to the floor.
Using the same scale along both horizontal axes preserves floorplan proportions, while the fixed vertical range keeps vertical sampling resolution independent of horizontal extent.
The floorplan undergoes the same horizontal transformation, preserving its correspondence with the 3D representation.

Anisotropic scaling inevitably distorts 3D proportions in the normalized space.
Region partitioning mitigates this distortion by reducing horizontal-to-vertical scale imbalance, while retaining the scene context needed to jointly generate layout anchors and contextual details.
After generation, the inverse transformation restores each region to the original scene coordinates for assembly.

\section{Experiments}
\label{sec:experiments}

\subsection{Experimental setup}
\label{sec:experimental_setup}

\paragraph{Data and splits.}
We choose HSSD~\cite{khanna2024hssd} as our primary evaluation dataset for its realistic interiors, textured architectural surfaces, and rich object content.
Additional evaluation results are provided in the supplementary material.
Furniture annotations use one SVG template per category, scaled to GT assets' horizontal bounding boxes, centered and rotated accordingly, without using mesh contours.
We construct training and internal validation sets from HSSD's official training split and evaluate on 39 houses from its released validation split.
Training comprises approximately 2,900 regions, including 1,917 augmentations recombining furniture groups and architectural backgrounds.
Internal validation comprises 48 regions from five scenes spanning floor areas and region counts, plus 150 uniformly sampled augmentations.

\paragraph{Implementation.}
We train the scene VAEs and finetune the TRELLIS.2 flow models with AdamW~\cite{loshchilov2019adamw}, keeping the DINO~\cite{simeoni2026dinov3} floorplan encoder frozen and sharing model weights across region types.
We use a $16^3$ latent grid for sparse structure and sparse $32^3$ grids for shape and material generation, with a $512^3$ O-Voxel output resolution.
Stage checkpoints are selected independently by validation flow-matching MSE.
Inference uses 50 steps per stage, with floorplan and text guidance scales of 1 and 3.
At test time, color palettes are sampled from training-set color statistics without using the appearance of the test scene.

\paragraph{Baselines.}
We compare eight baselines from two scene-generation paradigms.
\emph{Decomposition-based methods}---ReSpace~\cite{bucher2025respace}, SemLayoutDiff~\cite{sun2026semlayoutdiff}, MiDiffusion~\cite{hu2026midiffusion}, PhyScene~\cite{yang2024physcene}, and DiffuScene~\cite{tang2024diffuscene}---construct scenes from explicit object layouts.
Their evaluated official default pipelines generate layouts from valid-region masks and retrieve assets from prebuilt libraries ($\dagger$ in \cref{tab:main_comparison}).
\emph{Holistic methods} synthesize scenes without object-level asset retrieval: HouseCrafter~\cite{chen2025housecrafter} lifts RGB-D views into 3D, CC3D~\cite{bahmani2023cc3d} generates layout-conditioned neural scenes, and WorldGrow~\cite{li2026worldgrow} generates 3D scene blocks.
We use released checkpoints trained on their respective datasets.
CC3D and HouseCrafter receive matched floorplans; WorldGrow does not support floorplan conditioning.
InSpace~\cite{koo2026inspace}, also based on TRELLIS.2, provides a qualitative reference using GT-rendered panoramas and is excluded from \cref{tab:main_comparison}.

\paragraph{Evaluation.}
We report FID~\cite{heusel2017fid}, RBF-MMD~\cite{gretton2012mmd}, and CLIP similarity~\cite{radford2021clip} over all valid views of a shared 24-view protocol.
FID and MMD pool images within each group; CLIP averages image--text cosine similarities to fixed captions equally over regions and seeds.
MMD and CLIP are multiplied by 100.
Rendering scores for decomposition-based methods and WorldGrow are reported as references because their conditioning inputs differ from ours.
Each method generates 1,000 samples per supported type (living room, bedroom, or dining room); overall rendering pools all evaluated types across 362 regions from 39 test houses, with three seeds per region and living-room fallback settings for types without released checkpoints.
Layout consistency uses macro-averaged furniture-area Recall and IoU over nonempty reference masks on $512\times512$ scene projections 0.2--1.5\,m above the floor.
Living rooms allow layout and qualitative comparisons across all baselines with released checkpoints; coverage of other types is incomplete.
FloorScape, CC3D, HouseCrafter, and GT meshes use the input floorplan as reference.
The decomposition-based results measure consistency with their own predicted layouts (\cref{tab:layout_consistency}).
Data construction, training settings, and evaluation procedures are detailed in the supplementary material.

\subsection{Visual quality}
\label{sec:visual_quality}

\Cref{tab:main_comparison} shows that FloorScape achieves the best FID and MMD across all evaluation groups, reducing overall FID by 38.14\% compared with ReSpace.
FloorScape also achieves the highest overall CLIP score (22.80), as well as the highest score in bedrooms.
In living rooms and dining rooms, its CLIP scores are only slightly below ReSpace and MiDiffusion, respectively, whose evaluated pipelines retrieve manually modeled objects from prebuilt asset libraries.
These comparisons show that fully generated scenes can match or exceed the rendering quality of asset-assembly pipelines under their respective input conditions.

\subsection{Layout adherence and scene richness}
\label{sec:layout_adherence}
\label{sec:scene_richness}

\begin{table}[t]
    \centering
    \caption{Living-room layout consistency: macro-averaged area Recall and IoU (\%). References are input floorplans (upper block) or each pipeline's predicted layouts (lower block). Different references preclude comparisons across blocks.}
    \label{tab:layout_consistency}
    \small
    \setlength{\tabcolsep}{5pt}
    \renewcommand{\arraystretch}{1.12}
    \begin{tabular*}{\columnwidth}{@{\extracolsep{\fill}}lrr@{}}
        \toprule
        Method & Recall & IoU \\
        \midrule
        \multicolumn{3}{l}{\textit{Reference: input floorplan}} \\
        GT mesh & 97.60 & 60.90 \\
        HouseCrafter & 60.05 & 21.01 \\
        CC3D & 80.66 & 24.49 \\
        FloorScape (Ours) & 93.85 & 55.48 \\
        \midrule
        \multicolumn{3}{l}{\textit{Reference: method-generated layout}} \\
        ReSpace & 88.52 & 87.66 \\
        SemLayoutDiff & 89.88 & 83.32 \\
        MiDiffusion & 91.14 & 89.56 \\
        PhyScene & 92.22 & 90.92 \\
        DiffuScene & 90.09 & 89.27 \\
        \bottomrule
    \end{tabular*}
\end{table}

\begin{figure}[t]
    \centering
    \includegraphics[width=\columnwidth]{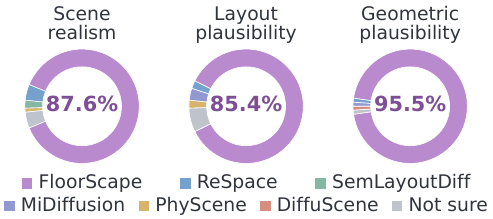}
    \caption{Pairwise user preferences. Centers show FloorScape's selection shares. The legend includes vote-receiving methods and \emph{Not sure} (no valid selection).}
    \label{fig:user_study}
\end{figure}

\Cref{tab:layout_consistency} shows that FloorScape achieves 93.85\% Recall and 55.48\% IoU.
Compared with the holistic methods CC3D and HouseCrafter, FloorScape is closer to GT in both measures.
The lower block characterizes layout-to-scene consistency for the evaluated decomposition-based pipelines.
Their closely matched Recall and IoU indicate that final scene occupancy largely remains within their own predicted layouts.

Recall measures coverage of annotated footprints, while IoU also reflects occupancy beyond the reference layout.
GT scenes exhibit high Recall but moderate IoU, reflecting unannotated content and differences between schematic symbols and projected geometry.
FloorScape follows this pattern, with plausible contextual completion illustrated in \cref{fig:demonstration,fig:qualitative_comparison}.

\subsection{User study}
\label{sec:user_study}

Seventeen participants, all providing informed consent, completed 89 pairwise comparisons across region types, each between FloorScape and one of eight baselines.
Each candidate was shown anonymously through a layout image, a top-down view, and an interior view, with randomized A/B assignment.
They selected a preferred result for scene realism (photorealistic appearance), layout plausibility (relative furniture positions and orientations), and geometric plausibility (absence of deformations and interpenetrations).

As shown in \cref{fig:user_study}, FloorScape is preferred in 87.6\%, 85.4\%, and 95.5\% of these comparisons for scene realism, layout plausibility, and geometric plausibility, respectively.
These preferences support the realism and spatial coherence of FloorScape's generated scenes.

\subsection{Floorplan conditioning ablations}
\label{sec:conditioning_ablation}

\begin{table}[t]
    \centering
    \caption{Living-room ablations with shared VAEs. \emph{w/ CNN}: a CNN trained from scratch replaces frozen DINO, retaining alignment. \emph{w/o alignment}: DINO features with the same 2D positional encoding enter TRELLIS.2's image-conditioning cross-attention. MMD and CLIP are scaled by 100; Recall and IoU (\%) use input layouts. Best rendering scores are bold.}
    \label{tab:conditioning_ablation}
    \footnotesize
    \setlength{\tabcolsep}{2pt}
    \renewcommand{\arraystretch}{1.12}
    \begin{tabular*}{\columnwidth}{@{\extracolsep{\fill}}lrrrrr@{}}
        \toprule
        Method & FID $\downarrow$ & MMD $\downarrow$ & CLIP $\uparrow$ & Recall & IoU \\
        \midrule
        GT mesh & \textemdash & \textemdash & \textemdash & 97.60 & 60.90 \\
        \midrule
        FloorScape & \textbf{88.29} & \textbf{18.13} & \textbf{20.86} & 93.85 & 55.48 \\
        FloorScape w/ CNN & 94.89 & 20.36 & 20.44 & 91.31 & 54.76 \\
        FloorScape w/o alignment & 95.23 & 21.44 & 20.38 & 87.23 & 67.32 \\
        \bottomrule
    \end{tabular*}
\end{table}

\begin{figure}[t]
    \centering
    \includegraphics[width=\columnwidth,trim=0 50bp 0 0,clip]{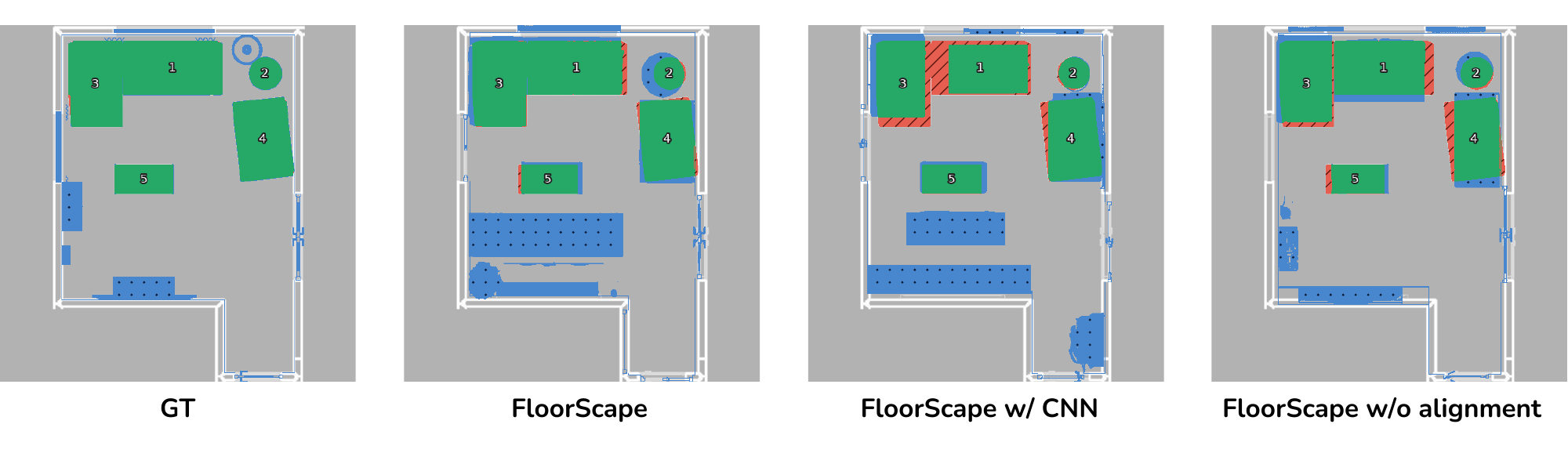}
    \par\smallskip
    {\scriptsize\noindent
    \makebox[.25\columnwidth][c]{\shortstack[t]{GT\\\strut}}%
    \makebox[.25\columnwidth][c]{\shortstack[t]{FloorScape\\\strut}}%
    \makebox[.25\columnwidth][c]{\shortstack[t]{FloorScape\\w/ CNN}}%
    \makebox[.25\columnwidth][c]{\shortstack[t]{FloorScape\\w/o alignment}}\par}
    \caption{Adherence in \cref{tab:conditioning_ablation} order, with the GT-mesh projection first. Relative to input layouts: solid green, overlap; hatched red, missing coverage; dotted blue, additional occupancy.}
    \label{fig:conditioning_adherence}
\end{figure}

Compared with \emph{w/o alignment} (\cref{tab:conditioning_ablation}), FloorScape improves Recall by 6.62 percentage points and reduces FID by 6.94, with consistent improvements in MMD and CLIP.
With the same 2D positional encoding, cross-attention learns associations between floorplan tokens and 3D queries, whereas explicit alignment fixes their horizontal correspondence.
The joint gains in adherence and rendering metrics support injecting this spatial prior directly into the generator.
The full model's IoU is closest to GT; IoU also penalizes unannotated occupancy and is interpreted jointly with Recall.
\Cref{fig:conditioning_adherence} visualizes these differences.

With explicit alignment retained, the frozen DINO encoder improves Recall by 2.54 percentage points over the CNN trained from scratch and improves all three rendering metrics.
These gains support using pretrained visual representations to supply effective floorplan features at aligned locations.

\begin{figure*}[t]
    \centering
    \includegraphics[width=\textwidth]{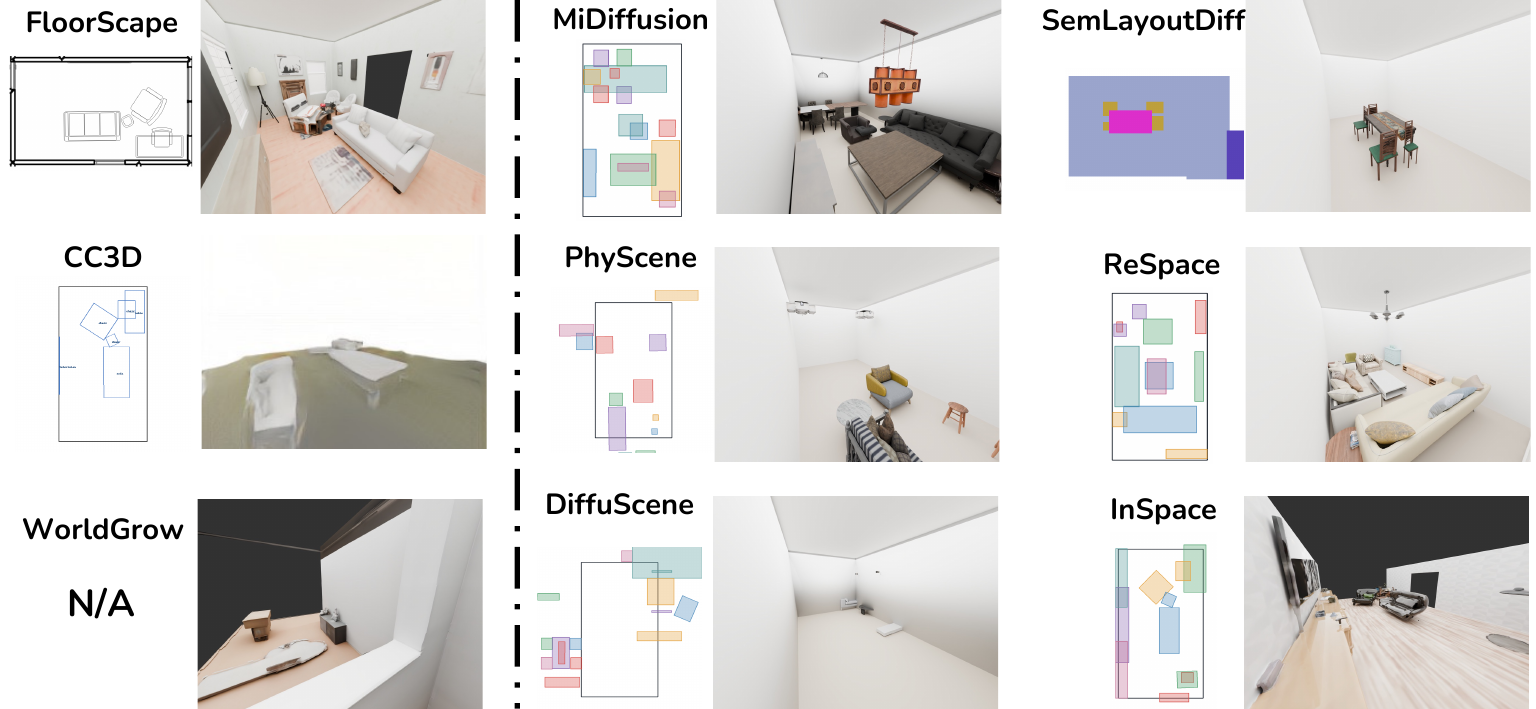}
    \caption{Living-room comparison. Left of the dashed line: holistic methods; right: methods with explicit object decomposition. CC3D uses a matched floorplan; WorldGrow has no floorplan input. Retrieval methods predict layouts from central valid-region masks; PhyScene enables collision guidance. InSpace uses a GT panorama and predicts the displayed layout. FloorScape provides textured floors, doors and windows, and rich contextual details. Other holistic results show lower visual quality; decomposition-based results exhibit layout conflicts, including intersecting sofas in MiDiffusion and ReSpace's table penetrating a wall and sofa.}
    \label{fig:qualitative_comparison}
\end{figure*}

\begin{figure}[t]
    \centering
    \includegraphics[width=\columnwidth]{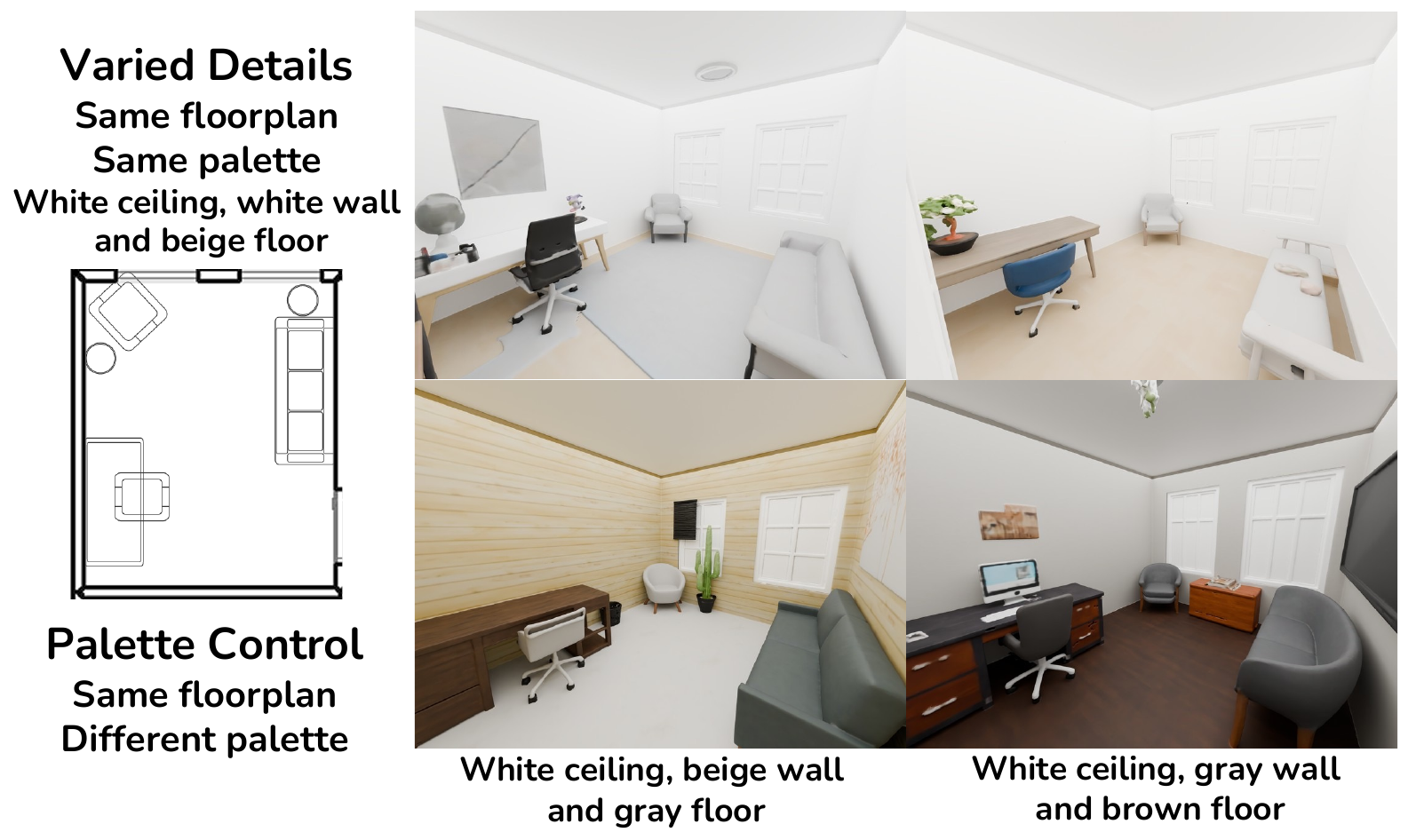}
    \caption{Diversity and palette control under one floorplan. Top (\emph{Varied Details}): fixed text, varied appearances and contextual details. Bottom (\emph{Palette Control}): changing textual palettes steers wall and floor appearance while preserving layout anchors.}
    \label{fig:diversity_control}
\end{figure}

\subsection{Region normalization ablation}
\label{sec:normalization_ablation}

\begin{table}[t]
    \centering
    \caption{Normalization ablation with unchanged architecture. FloorScape uses anisotropic scaling. MMD and CLIP are scaled by 100; Recall and IoU (\%) use input layouts. Best rendering scores are bold.}
    \label{tab:normalization_ablation}
    \small
    \setlength{\tabcolsep}{3pt}
    \renewcommand{\arraystretch}{1.08}
    \begin{tabular*}{\columnwidth}{@{\extracolsep{\fill}}lrrrrr@{}}
        \toprule
        Variant & FID $\downarrow$ & MMD $\downarrow$ & CLIP $\uparrow$ & Recall & IoU \\
        \midrule
        \multicolumn{6}{l}{\textit{Overall}} \\
        GT mesh & \textemdash & \textemdash & \textemdash & 90.81 & 52.74 \\
        FloorScape & \textbf{21.02} & \textbf{11.91} & \textbf{22.80} & 81.21 & 44.86 \\
        Isotropic & 25.94 & 13.74 & 22.53 & 81.04 & 42.98 \\
        \midrule
        \multicolumn{6}{l}{\textit{Living room}} \\
        GT mesh & \textemdash & \textemdash & \textemdash & 97.60 & 60.90 \\
        FloorScape & \textbf{88.29} & \textbf{18.13} & \textbf{20.86} & 93.85 & 55.48 \\
        Isotropic & 95.03 & 20.26 & 20.65 & 93.12 & 54.86 \\
        \midrule
        \multicolumn{6}{l}{\textit{Bedroom}} \\
        GT mesh & \textemdash & \textemdash & \textemdash & 93.47 & 67.51 \\
        FloorScape & \textbf{37.56} & \textbf{15.31} & \textbf{22.89} & 91.40 & 62.56 \\
        Isotropic & 45.73 & 19.31 & 22.36 & 90.74 & 60.62 \\
        \midrule
        \multicolumn{6}{l}{\textit{Dining room}} \\
        GT mesh & \textemdash & \textemdash & \textemdash & 92.02 & 66.49 \\
        FloorScape & \textbf{104.24} & \textbf{15.23} & \textbf{21.01} & 87.12 & 65.32 \\
        Isotropic & 108.46 & 16.91 & 20.64 & 86.23 & 62.30 \\
        \bottomrule
    \end{tabular*}
\end{table}

We finetune VAEs and flow models with isotropic normalization, retaining FloorScape's architecture (\cref{tab:normalization_ablation}).
Anisotropic normalization improves FID, MMD, and CLIP in every evaluation group, reducing overall FID from 25.94 to 21.02.
Recall is modestly higher in every group, while IoU moves closer to the corresponding GT-mesh scores.
These results support separate horizontal and vertical scales for preserving vertical information within the fixed-resolution representation, with the main gains in rendering quality.

\subsection{Qualitative results}
\label{sec:qualitative_comparison}

\Cref{fig:qualitative_comparison} highlights FloorScape's visual quality across furnishings, architectural components, and contextual details.
Its generated scene combines textured flooring and modeled doors and windows with rugs, lighting, wall decorations, and tabletop objects, forming a richly furnished interior around the specified layout anchors.
CC3D produces coarse, blurred surfaces.
MiDiffusion and ReSpace render particularly sharp individual objects through asset retrieval, but their displayed rooms have plain structural surfaces and omit doors and windows, forming closed enclosures.
InSpace produces textured structural surfaces, yet its shown furniture and surfaces remain visibly distorted.

Sharp individual assets also do not guarantee a plausible scene arrangement.
In the shown MiDiffusion result, the two central sofas overlap and interpenetrate; in ReSpace, the foreground round table intersects both the wall and a sofa.
Other asset-assembly results place furniture beyond the supplied valid region or leave sparse interiors.
PhyScene exhibits placement conflicts even with collision guidance enabled.
FloorScape preserves the annotated arrangement while completing the space with contextual details.
\Cref{fig:demonstration} further illustrates preserved door and window positions, naturally oriented chairs, and additions such as rugs, tabletop accessories, and clothing.
Together, these examples highlight the value of jointly generating layout anchors and contextual details for coherent scene appearance and spatial organization.

\Cref{fig:diversity_control} illustrates diversity and appearance control under a fixed floorplan.
With both the floorplan and text held fixed (top row), generated scenes vary in chair designs, desk accessories, and wall decorations while retaining the specified furniture arrangement.
Changing the textual palette (bottom row) steers the wall and floor colors toward distinct combinations, such as beige walls with gray flooring or gray walls with brown flooring, while maintaining furniture placement and architectural openings.
These examples illustrate complementary control: floorplans constrain spatial organization and textual palettes guide overall appearance, while contextual details remain diverse.

\section{Conclusion}
\label{sec:conclusion}

We presented FloorScape, a floorplan-conditioned 3D generative model for rich and faithful indoor scene synthesis.
Our spatially aligned floorplan conditioning complements textual semantic guidance, enabling a shared model to jointly generate layout anchors and contextual details.
Anisotropic normalization preserves vertical detail within a fixed-resolution scene representation.
Experiments show strong layout adherence and visual quality, with user preferences supporting scene realism and spatial coherence.
These photorealistic scenes offer potential for interior design, virtual content creation, and embodied simulation.
Limitations are discussed in the supplement.

\section*{LLM Usage Statement}
We used OpenAI Codex to assist with editing and refining author-prepared text, related-work and citation material, experimental procedures and analyses, figures, and data preparation and annotation.
Codex also generated code that the authors reviewed, edited, or approved.
GPT-6 Astra was used to generate layout descriptions as fixed reference captions for CLIP evaluation across methods.
Research ideas, hypotheses, claims, and conclusions were developed by the authors.
The authors take full responsibility for all submitted content.

{
    \small

}

\clearpage
\pdfbookmark[0]{Supplementary Material}{supplement}


\section*{Supplementary material}

# FloorScape: Rich and Faithful 3D Indoor Scene Generation from Floorplans

Supplementary Material

**Overview of Supplementary Material.**

- **Section A: Benchmark Discussion and Evaluation on 3D-FRONT**
- **Section B: User Study Protocol and Interface**
- **Section C: Data Construction and Region Partitioning**
- **Section D: Implementation Details and Evaluation Protocols**
- **Section E: Additional Qualitative Results and Limitations**

## A. Benchmark Discussion and Evaluation on 3D-FRONT

**Why HSSD for primary evaluation.** While many prior decomposition-based methods train and evaluate on 3D-FRONT [6], its rooms are frequently sparse and simplistic compared with artist-authored scenes in HSSD [13] (Figs. S1 and S2). This makes 3D-FRONT less suitable for our goal of jointly synthesizing faithful layout anchors $\mathcal{A}$ and rich contextual details $\mathcal{D}$ for two concrete reasons observed in our dataset audit (Tab. S1).

First, in our audit of the released native datasets without augmentation, 3D-FRONT exhibits an object-count distribution heavily concentrated at small item counts, narrower category coverage, and heavy asset repetition, whereas native HSSD spans a broader object-count distribution across diverse room scales (Tab. S1 and Figs. S1 and S2a). To align room composition across both native datasets without augmentation, we evaluate their shared core residential room types—living rooms, dining rooms, and bedrooms—excluding compact utility/wet areas that are largely absent from 3D-FRONT. Across all 19,636 furnished living, dining, and bedroom rooms in our export of raw 3D-FRONT (6,813 houses), rooms average only 8.2 resolved CAD objects from 3D-FUTURE [7] (59.3% contain $\leq 7$ objects and only 2.3% reach 21+) drawn from 49 native categories (52 across all 23,554 furnished rooms); because 3D-FUTURE's standalone furniture taxonomy omits soft furnishings and small props, 0.0% of these exported rooms contain a resolved standalone CAD instance labeled as a rug, curtain, wall art, plant, or tabletop accessory. Moreover, although raw 3D-FRONT contains $17.2\times$ more furnished rooms than native HSSD (23,554 vs. 1,366), this larger room count does not translate into commensurate asset diversity across the corpus: its 176,826 object instances draw from 14,051 CAD models ($12.6\times$ average instances per unique model), whereas native HSSD's 1,366 source regions draw 21,865 instances from 9,530 distinct 3D assets ($2.3\times$ average instances per unique asset). By contrast, the 460 native source living, dining, and bedroom regions in HSSD average 27.4 objects per region ($3.3\times$ higher, with 95.0% containing $\geq 8$ objects and 52.4% reaching 21+) across 336 native semantic categories (418 across all 1,366 native source regions; category counts reflect each dataset's native taxonomy granularity), and 98.5% of these regions contain at least one resolved standalone instance across those five contextual-decor strata. In addition, although the

Table S1. Direct comparison of scene richness and physical layout defects across the shared core residential room types (living rooms, dining rooms, and bedrooms) in native 3D-FRONT and native HSSD (without augmentation). Richness spans all 19,636 raw furnished core rooms in 3D-FRONT vs. all 460 native source core regions in HSSD (category counts use each dataset's native taxonomy; decor coverage counts rooms containing at least one resolved standalone instance across the five decor strata). Physical layout defects are audited identically on the 6,327 core rooms (5,506 train + 821 test) within the 7,942 jointly assessable rooms of the 3D-FRONT split released with MIDI [12] vs. the same 460 HSSD regions, with geometric criteria detailed in the text.

| Benchmark Metric / Diagnostic | 3D-FRONT | HSSD (Native) |
| --- | --- | --- |
| *Scene Richness & Diversity (Living / Dining / Bedroom)* | | |
| Mean objects per room / region | 8.2 | **27.4** |
| Distinct object categories | 49 | **336** |
| Rooms w/ contextual decor ($\geq 1$ stratum) | 0.0% | **98.5%** |
| *Physical Layout Defects (Living / Dining / Bedroom)* | | |
| Rigid-furniture boundary violation | 16.6% | **2.8%** |
| Navigation failure (disconnected islands) | 13.2% | **5.2%** |
| Blocked room entrance (all doorways) | 3.5% | **0.2%** |
| Combined layout defect (union) | 29.2% | **8.3%** |
| Defect-free rooms | 70.8% | **91.7%** |

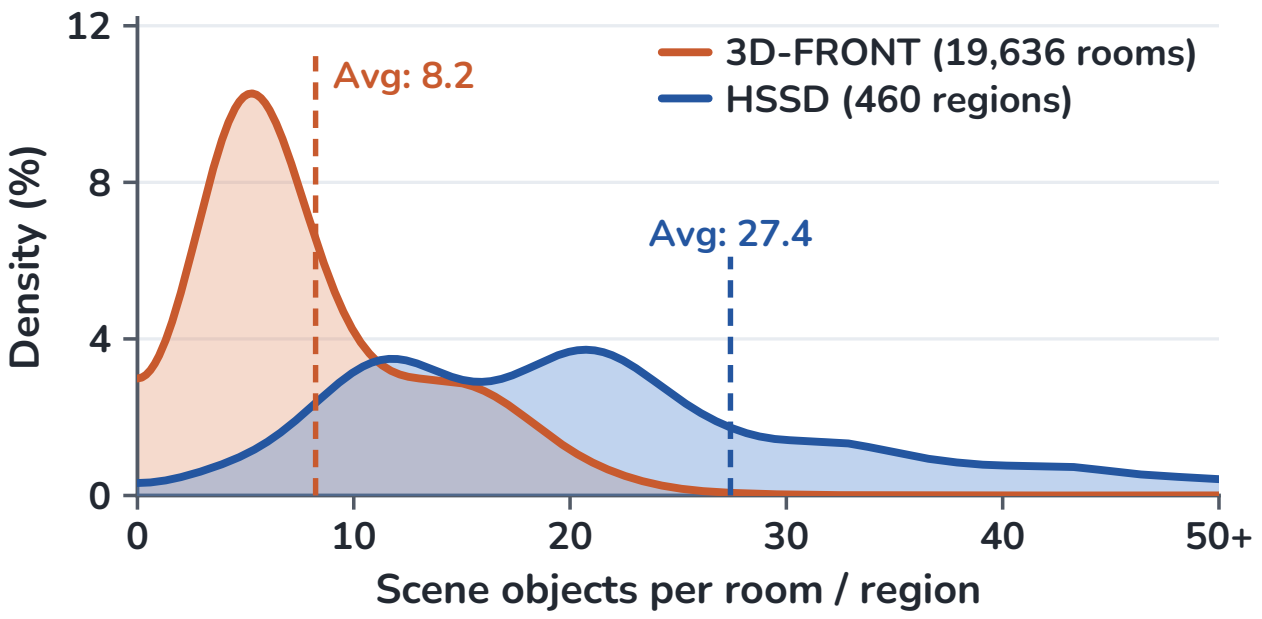


Figure S1. Per-room/region object count distribution across the shared core residential room types (living rooms, dining rooms, and bedrooms) in raw 3D-FRONT (19,636 furnished rooms) vs. native HSSD (460 source regions, without augmentation).

raw 3D-FRONT toolbox supports textured architectural surfaces, standard preprocessed 3D-FRONT scene-synthesis setups typically omit wall and floor textures (rendering on untextured white/gray shells), leaving contextual details $\mathcal{D}$ largely absent from common benchmark configurations.

Second, prior work [18, 24] has reported frequent physical and functional layout defects in raw 3D-FRONT scenes. Our unified audit directly quantifies these defects across the exact same shared core residential room types—covering 6,327 assessable living, dining, and bedroom rooms in 3D-FRONT and all 460 native source living, dining, and bedroom regions in HSSD under identical geometric criteria (Tab. S1): (i) *Rigid-furniture boundary violation*, where a rigid furniture footprint extends by $> 2\%$ outside the $+5$ cm buffered floor polygon (excluding non-rigid soft decor such as plants, rugs, curtains, wall art, and small props, which are not annotated as standalone instances in 3D-FUTURE); (ii) *Navigation failure*, where stationary rigid furniture (excluding movable chairs and stools that occupants routinely tuck or shift) with a $0.6$ m body clearance ($0.3$ m radius, height $[0.05, 1.70]$ m) splits navigable floor space into two or more disconnected islands of at least $0.25\,m^2$ that isolate $\geq 20\%$ of total navigable area (filtering out negligible behind-furniture corners); and (iii) *Blocked room entrance*, where all baseline-passable doorways of a room with $\geq 0.25\,m^2$ interior navigable space are obstructed by furniture ($> 0.40$ m from the doorway segment to interior navigable space). Under this unified audit, $16.6\%$ of 3D-FRONT rooms exhibit rigid-furniture boundary violations (Fig. S2c), $13.2\%$ suffer from navigation failure (Fig. S2d), and $3.5\%$ have all entrances blocked (Fig. S2b), totaling $29.2\%$ defective rooms ($70.8\%$ defect-free), alongside occasional semantic mismatches (e.g., bunk beds placed inside `LivingRoom`-labeled rooms). By contrast, native HSSD exhibits $5.9\times$ fewer boundary violations ($2.8\%$), $2.5\times$ fewer navigation failures ($5.2\%$), and virtually no blocked entrances ($0.2\%$), totaling only $8.3\%$ overall ($3.5\times$ lower than 3D-FRONT); qualitatively, HSSD's rare boundary flags are also substantially milder than 3D-FRONT's wall-crossing furniture extrusions, typically involving minor edge overhangs of wall-mounted shelves or built-in cabinetry. Together with artist-designed surface textures and rich everyday objects, these findings directly motivate using HSSD for primary evaluation of both layout faithfulness and contextual richness.

**Experimental setup on 3D-FRONT.** To provide an in-domain comparison on 3D-FRONT alongside our primary HSSD evaluation, we evaluate on living rooms—matching the common comparison scope in Sec. 4.1, where every room-type-specific baseline in our study provides a public checkpoint—generating 1,000 scenes per method across the 39 boundary-screened `LivingRoom` test scenes from 3D-FRONT (25–26 fixed seeds per room). We compare FloorScape against both decomposition-based asset-retrieval pipelines (ReSpace [3], MiDiffusion [11], and DiffuScene [22]) and floorplan-conditioned holistic methods trained on 3D-FRONT (HouseCrafter [4] and CC3D [1]). In our reproduction using HouseCrafter's publicly released checkpoint and default post-processing pipeline, we observed severe mesh fragmentation even on native 3D-FRONT inputs; its scores are therefore reported solely for reference. For FloorScape, we evaluate both zero-shot transfer of our HSSD-trained model and in-domain finetuning on the boundary-screened 3D-FRONT training split initialized from our HSSD flow weights, keeping the VAEs fixed and retaining the same inference guidance scales ($s_F = 1, s_T = 3$). Because the HSSD-pretrained model already encodes strong spatial layout priors and the screened 3D-FRONT split is compact, finetuning converges within 2,250–3,500 optimization steps using an EMA decay of $0.9995$.

**Rendering and layout adherence protocols.** Following the orthographic top-down rendering convention commonly adopted by 3D-FRONT benchmarks such as MiDiffusion [11] and ReSpace [3], we render top-down views of each generated scene and compute our visual metrics (FID, RBF-MMD, and image–text CLIP cosine similarity) on these renderings. To match the untextured white-floor convention of the preprocessed 3D-FRONT split during orthographic rendering, generated scenes use a pure-white GT floor-footprint overlay lifted by $6$ cm, with the overhead light placed below any generated top surface when rendering top-down views; all layout Recall and IoU metrics are computed directly on the unmodified exported 3D meshes. Consistent with Tab. 2, furniture-area Recall and IoU measure two distinct notions of layout consistency depending on each method's evaluation interface: input-floorplan adherence against the input floorplan for floorplan-conditioned holistic methods (FloorScape, HouseCrafter, and CC3D), versus layout-to-geometry realization consistency against each pipeline's own intermediate predicted layout for decomposition-based methods evaluated under our boundary-only setup without external furniture anchors. Because the reference masks differ across the two groups, we report these numbers separately for reference rather than drawing direct cross-group superiority or equivalence claims.

**Results and discussion.** Table S2 and Fig. S3 present the quantitative and qualitative comparisons. Even without 3D-FRONT training, zero-shot FloorScape substantially outperforms in-domain holistic baselines across all metrics and already surpasses the in-domain CAD-retrieval baseline DiffuScene in both FID and CLIP. In-domain finetuning

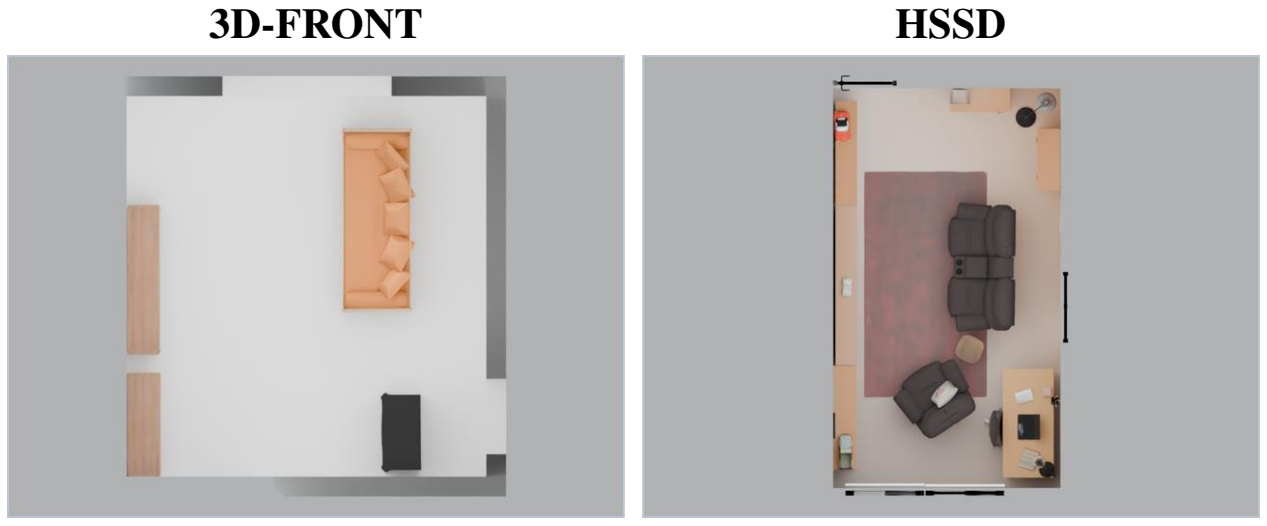



(a) **Overly simplistic scenes vs. HSSD.** Sparse isolated furniture without small objects in 3D-FRONT (with untextured shells in standard preprocessed setups), contrasted with a richly detailed HSSD scene.

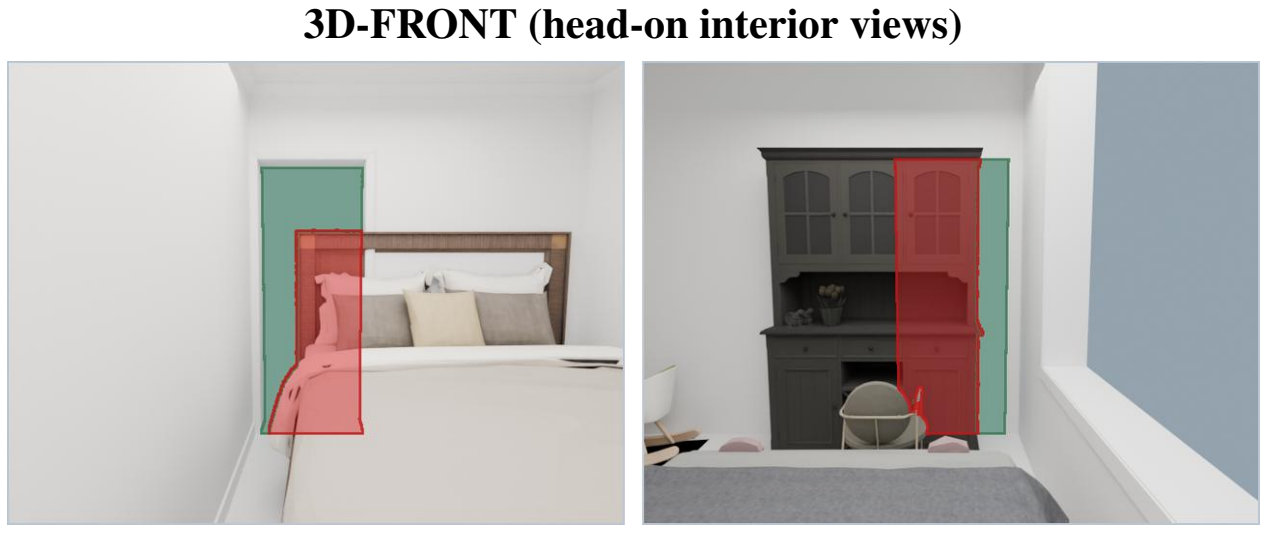



(b) **Blocked room entrances.** Head-on interior views showing primary furniture (left: king-size bed; right: sideboard cabinet) placed directly across the sole doorway, with unobstructed and obstructed doorway regions highlighted in green and red, respectively.

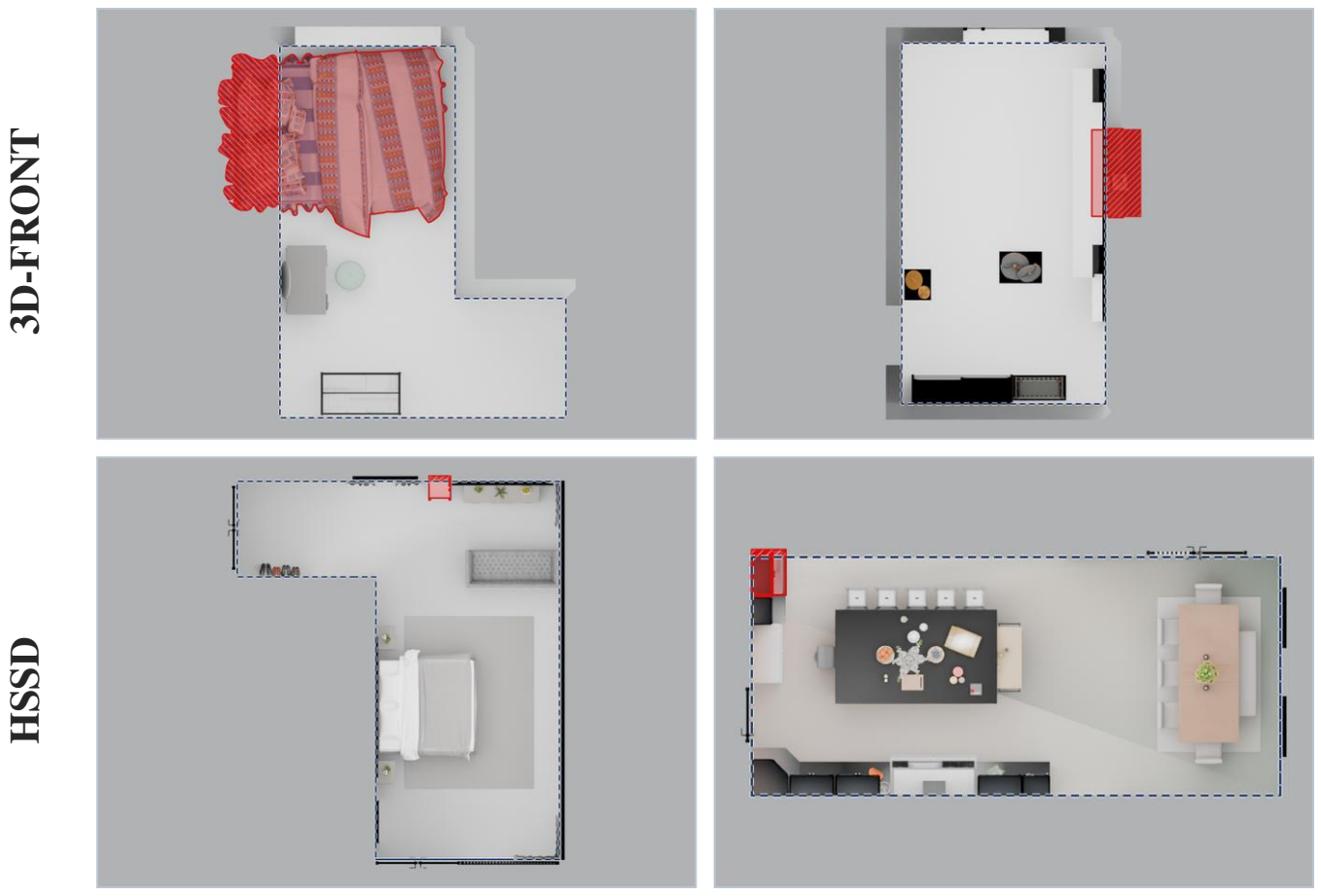



(c) **Rigid-furniture boundary violations.** Top (3D-FRONT): large rigid furniture (bed, coffee table) crosses walls and protrudes well outside the room boundary (dashed line; out-of-boundary parts highlighted in red). Bottom (HSSD): rare boundary flags are markedly milder, typically minor edge overhangs of wall-mounted shelves or built-in cabinetry.

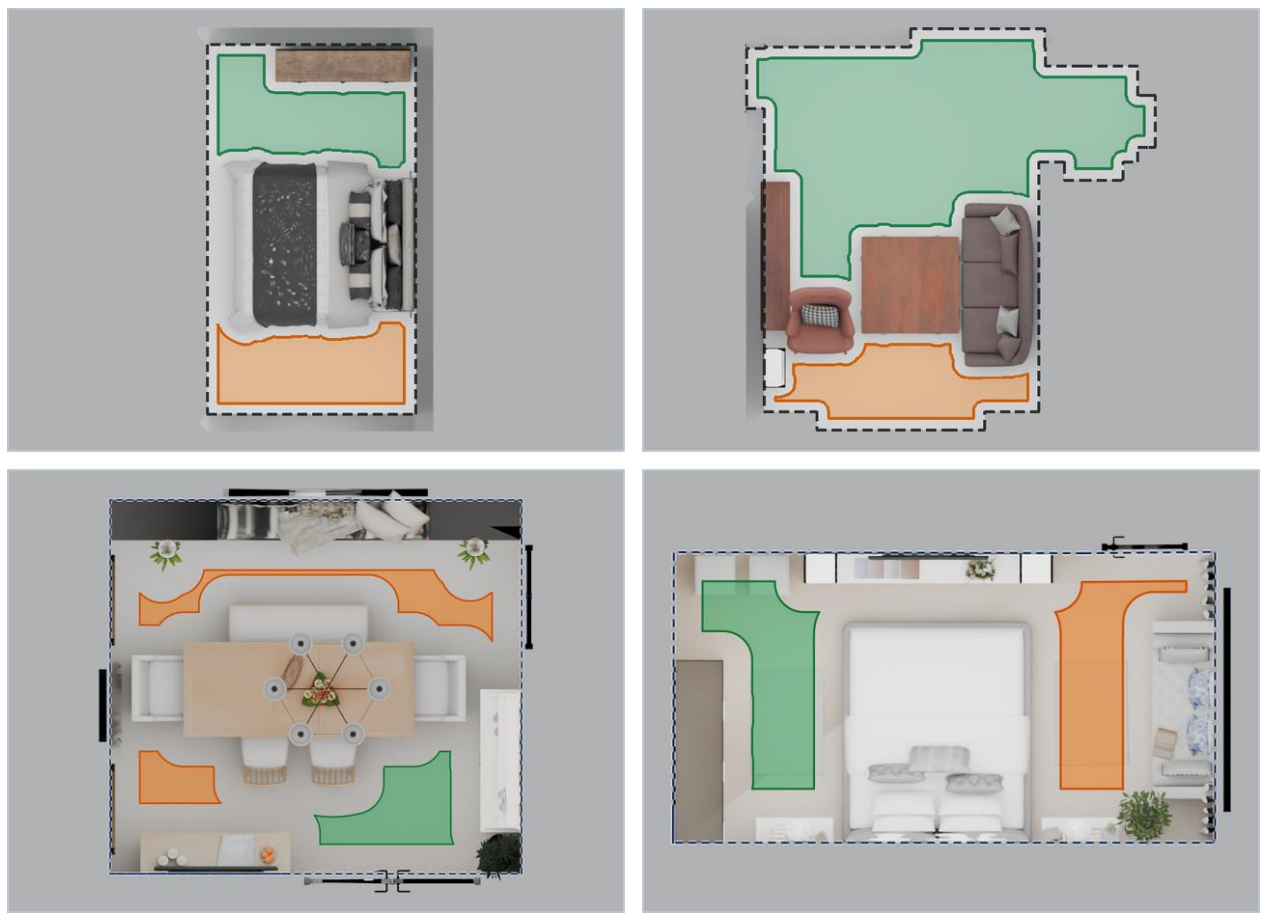

(d) **Navigation failures (disconnected islands).** Top (3D-FRONT): oversized or poorly placed furniture bisects compact rooms into disconnected navigable islands (green and orange under $0.6\,\mathrm{m}$ clearance). Bottom (HSSD): rarer splits occur in larger multi-zone rooms across narrow furniture passages.

Room boundary | Out-of-boundary extrusion | Main navigable zone | Isolated island ($\geq 0.25\,\mathrm{m}^2$)

Figure S2. Qualitative comparison on 3D-FRONT [6] versus native HSSD [13] using representative examples from our dataset audit, illustrating scene simplicity and physical layout defects.

Table S2. Living-room evaluation on 3D-FRONT (1,000 generated scenes per method across 39 boundary-screened test living rooms, orthographic top-down protocol). MMD and CLIP are scaled by 100. Recall and IoU (%) measure adherence to the input floorplan for floorplan-conditioned methods and to each pipeline's own predicted intermediate layout for decomposition-based methods (†). Values in bold denote the best rendering results before rounding. † marks methods that retrieve 3D-FUTURE CAD assets.

| Method | Train Data | Representation | FID ↓ | MMD ↓ | CLIP ↑ | Recall | IoU |
| --- | --- | --- | --- | --- | --- | --- | --- |
| ReSpace† [3] | 3D-FRONT | Retrieved CAD | 155.06 | 15.87 | **23.92** | 88.81 | 87.89 |
| MiDiffusion† [11] | 3D-FRONT | Retrieved CAD | 159.17 | **12.59** | 23.29 | 91.48 | 89.68 |
| DiffuScene† [22] | 3D-FRONT | Retrieved CAD | 180.22 | 20.50 | 22.22 | 91.01 | 90.20 |
| HouseCrafter [4] | 3D-FRONT | RGB-D TSDF mesh | 433.53 | 64.09 | 12.12 | 65.82 | 17.52 |
| CC3D [1] | 3D-FRONT | 3D NeRF | 263.50 | 40.90 | 16.35 | 84.96 | 20.07 |
| FloorScape (Zero-shot) | HSSD | Generated mesh | 172.46 | 24.92 | 23.05 | 90.63 | 50.70 |
| FloorScape (Finetuned) | HSSD → 3D-FRONT | Generated mesh | **150.09** | 19.04 | 23.07 | 91.15 | 61.32 |

further reduces FID by $13.0\%$ ($-22.37$) and boosts furniture IoU by $10.62$ percentage points, achieving the best FID among all compared methods—improving upon ReSpace and MiDiffusion by $3.2\%$ and $5.7\%$, respectively, while generating complete 3D meshes and PBR materials without CAD retrieval. As seen in Fig. S3, finetuning largely

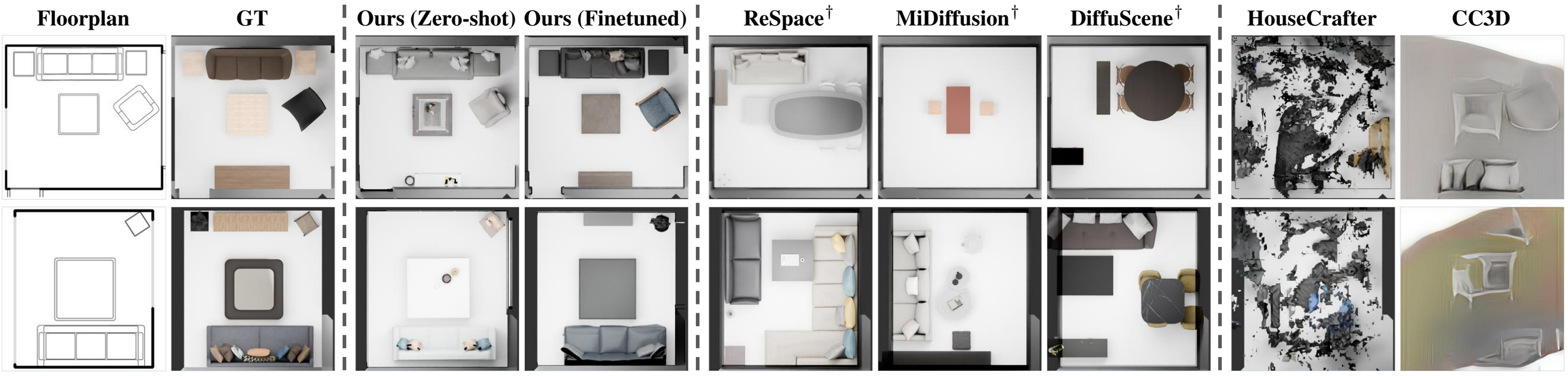


Figure S3. Qualitative comparison on 3D-FRONT test living rooms (orthographic top-down protocol; vertical dashed lines separate input/GT references, our variants, decomposition-based pipelines, and prior holistic methods). FloorScape adheres closely to the input floorplans in both settings: zero-shot transfer preserves HSSD-learned contextual details (e.g., rugs and tabletop items), whereas 3D-FRONT finetuning maintains layout adherence while adapting furniture and room surfaces to the untextured-shell style of the preprocessed benchmark split. Under our boundary-only evaluation setup, decomposition-based retrieval pipelines (†) receive room boundaries or room-type prompts without external furniture anchors and synthesize their own CAD arrangements, while HouseCrafter and CC3D exhibit geometric fragmentation or blurring.

preserves the model's floorplan adherence while adapting furniture and room appearances to the visual style typical of 3D-FRONT. On input-floorplan adherence, FloorScape achieves $91.15\%$ Recall and $61.32\%$ IoU against the external SVG layouts. Schematic-to-mesh shape differences, unannotated content, and placement errors can all contribute to this gap.

In RBF-MMD, finetuned FloorScape improves over zero-shot transfer by $23.6\%$ and outperforms DiffuScene and all holistic baselines, while remaining higher than MiDiffusion and ReSpace. Following the standard two-sample definition [8] between a generated distribution $P$ and the reference distribution $Q$, squared RBF-MMD decomposes as $\mathrm{MMD}^2(P, Q) = K_{PP} + K_{QQ} - 2K_{PQ}$, where $K_{PQ}$ denotes the mean cross-distribution kernel similarity under the fixed Inception feature map and bandwidth, and $K_{PP}$ denotes within-method self-similarity (lower values reflect greater sample dispersion). Numerically, finetuned FloorScape exhibits higher average cross-kernel similarity ($K_{PQ} = 0.602$) than both ReSpace ($0.597$) and MiDiffusion ($0.582$), while its higher overall MMD is driven by a larger self-similarity term $K_{PP}$ ($0.636$ vs. $0.616$ and $0.577$). This decomposition is consistent with differences in conditional diversity under our evaluation setup: because ReSpace and MiDiffusion condition only on room boundaries without external furniture anchors, sampling 25–26 seeds per room yields $38\%$–$57\%$ larger within-room pairwise feature distances ($233.9$ and $264.7$ vs. $169.1$ for FloorScape; $142.1$ for floorplan-conditioned CC3D), which is accompanied by a lower $K_{PP}$.

Taken together, these results show that FloorScape transfers effectively to 3D-FRONT while clarifying how benchmark characteristics relate to our task motivation. Decomposition-based retrieval pipelines predict coarse object layouts and populate them with pre-authored 3D-FUTURE CAD models, so their visual fidelity relies on the external asset library rather than scene-level supervision of surface textures or small objects. By contrast, our goal is end-to-end conditional 3D generation that jointly synthesizes layout anchors and rich contextual details from floorplans, where output richness is directly governed by the training distribution. While zero-shot FloorScape preserves HSSD-learned surface textures, rugs, and tabletop items, finetuning on the preprocessed 3D-FRONT split causes generated rooms to omit small contextual objects and adopt untextured shells (Fig. S3), matching the benchmark training distribution and motivating our use of HSSD for primary evaluation.

## B. User Study Protocol and Interface

**Interface and evaluation instructions.** To provide full transparency on the human evaluation in Sec. 4.4, Fig. S4 shows the web interface presented to the 17 participants across 89 pairwise trials spanning multiple functional region types. All participants provided informed consent prior to participating, and no time limit was imposed so visual and structural details could be inspected carefully. In each trial, FloorScape was paired with one of the eight baselines under anonymous labels (*Candidate A* and *Candidate B*) with randomized left/right assignment. One interior view per candidate was displayed at a time (*View Set 1*); participants could switch both candidates synchronously among three camera viewpoints, alongside matched 2D layout images with orthographic top-down renderings (*View Set 2*) on the left side of the interface. Following Sec. 4.4, participants selected a preferred candidate along three criteria:

- **Scene realism:** *Which candidate exhibits a more photo-*

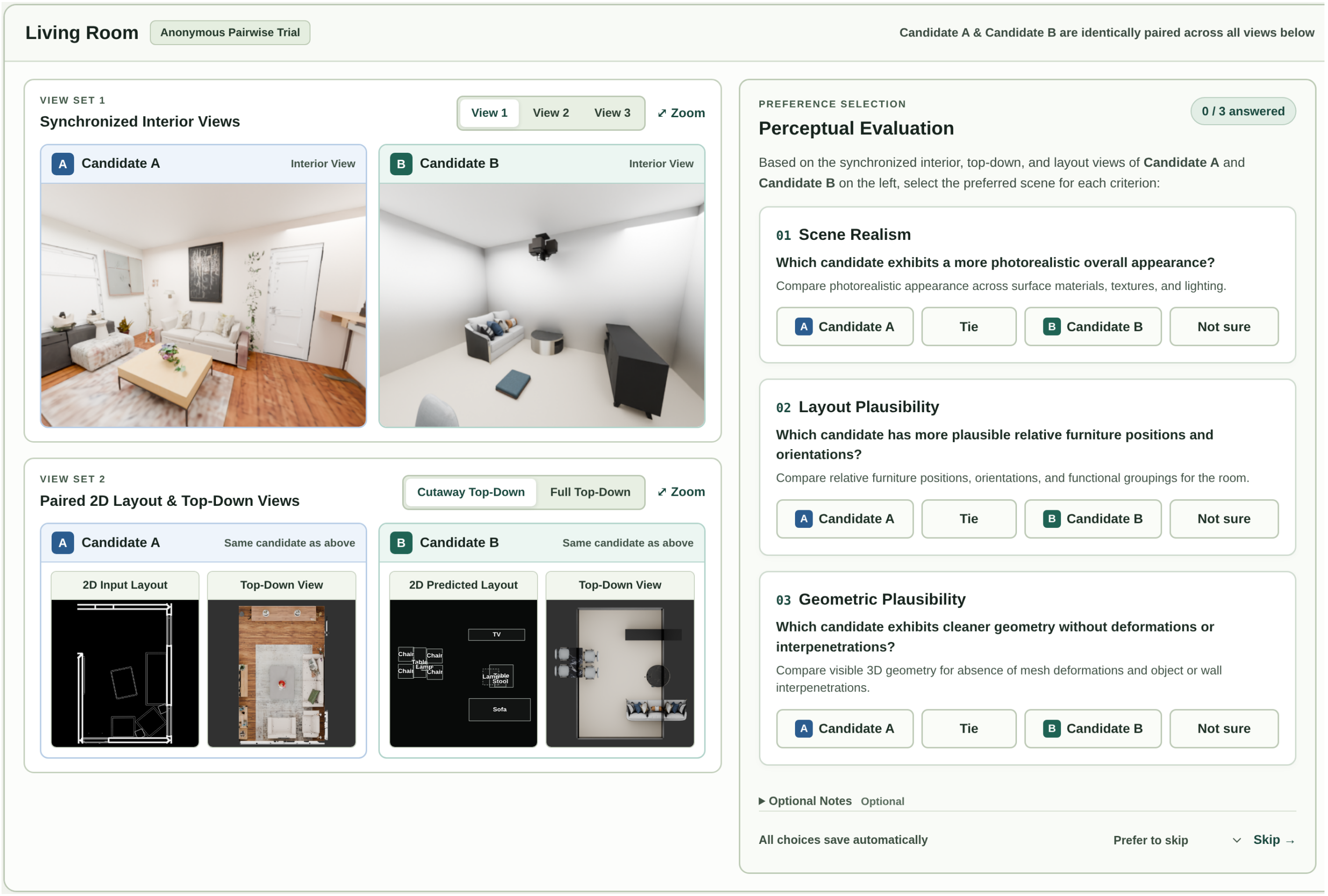



Figure S4. Evaluation interface used in our anonymous pairwise user study (Sec. 4.4). Within each trial, *Candidate A* and *Candidate B* refer to the exact same pair of scenes across both view sets on the left—an interior view with controls to switch both candidates synchronously among three camera viewpoints (*View Set 1*) and paired 2D layout references with orthographic top-down renderings (*View Set 2*)—while participants record single-choice preferences along the three perceptual criteria on the right. Method identities were hidden and left/right assignments were balanced and randomized across trials.

Table S3. Pairwise user-study vote counts and win rates across 89 comparisons (17 participants across multiple region types). Each trial paired FloorScape anonymously against one of the eight baselines, balanced across opponents.

| Candidate | Realism | Layout | Geometry | Trials |
| --- | ---: | ---: | ---: | ---: |
| **FloorScape (Ours)** | **78 (87.6%)** | **76 (85.4%)** | **85 (95.5%)** | **89** |
| ReSpace [3] | 4 (36.4%) | 2 (18.2%) | 1 (9.1%) | 11 |
| MiDiffusion [11] | 0 (0.0%) | 3 (27.3%) | 1 (9.1%) | 11 |
| PhyScene [24] | 1 (9.1%) | 2 (18.2%) | 0 (0.0%) | 11 |
| SemLayoutDiff [21] | 2 (18.2%) | 0 (0.0%) | 0 (0.0%) | 11 |
| DiffuScene [22] | 0 (0.0%) | 0 (0.0%) | 1 (9.1%) | 11 |
| HouseCrafter [4] | 0 (0.0%) | 0 (0.0%) | 0 (0.0%) | 11 |
| CC3D [1] | 0 (0.0%) | 0 (0.0%) | 0 (0.0%) | 12 |
| WorldGrow [15] | 0 (0.0%) | 0 (0.0%) | 0 (0.0%) | 11 |
| *Not sure* | 4 (4.5%) | 6 (6.7%) | 1 (1.1%) | 89 |

*realistic overall appearance?* (evaluating photorealistic appearance across surface materials, textures, and lighting).

- **Layout plausibility:** *Which candidate has more plausible relative furniture positions and orientations?* (evaluating relative furniture positions, orientations, and functional groupings).
- **Geometric plausibility:** *Which candidate exhibits cleaner geometry without deformations or interpenetrations?* (evaluating absence of mesh deformations and object or wall interpenetrations).

**Pairwise preference breakdown.** Table S3 summarizes the vote counts and pairwise win rates complementing Fig. 3. Across all 89 comparisons, FloorScape is preferred in 78/89 trials (87.6%) for scene realism, 76/89 (85.4%) for layout plausibility, and 85/89 (95.5%) for geometric plausibility. Examining individual baselines, the strongest com-

peting win rates reach only 36.4% (ReSpace on scene realism), 27.3% (MiDiffusion on layout plausibility), and 9.1% (on geometric plausibility), while HouseCrafter, CC3D, and WorldGrow receive zero preference votes across all criteria.

## C. Data Construction and Region Partitioning

**Floorplan symbol construction.** Each regional floorplan $F_r$ is stored as a vector SVG drawing before feature extraction. Architectural walls, doors, and windows are rendered from structural slices, while each annotated furniture category uses a single category-specific schematic SVG template. Each template is scaled to match the horizontal bounding-box extents of the corresponding ground-truth (GT) asset, placed at its center, and rotated to its canonical orientation. Because every instance of a category shares the same schematic symbol rather than projecting GT 3D mesh contours, test-time floorplans specify layout anchors without leaking instance-specific 3D silhouettes. Vector floorplans undergo the exact same horizontal translation and scaling $L_r^{-1}$ as their paired 3D regions (Eq. (7)), preserving pixel-accurate horizontal registration with the 3D latent grid.

**Rule-based region partitioning.** Given a 2D house floorplan with room-type text labels and a metric pixel scale, our rule-based algorithm partitions the interior into functional regions without accessing 3D geometry or GT region polygons:

1. *Wall extraction and doorway closing.* Room-label tokens are detected via lightweight OCR to serve as region seeds, after which text pixels are removed. Morphological closing bridges narrow doorway gaps ($\leq 1.1$ m) along extracted structural walls, isolating wall-enclosed connected components with area $\geq 0.6\,\mathrm{m}^2$ and minimum free-space clearance $\geq 0.22$ m while discarding exterior background.
2. *Seed-gated collinear bridging and alcove capping.* Along both orthogonal axes, collinear wall segments with $\geq 0.18$ m structural support bridge open functional spans up to 4.5 m, while three-sided alcoves receive perpendicular endpoint caps up to 3.0 m (relaxed to 3.5 m under a rectangularity-preservation guard if two room seeds remain unseparated). Candidate barriers are retained only if they separate distinct room-name seeds into subregions of at least $0.3\,\mathrm{m}^2$, preventing dangling cuts.
3. *Open-plan reflex cuts and wall-axis continuation.* For open-plan components still containing two room seeds, the algorithm searches orthogonal L-shaped cuts aligned with existing wall directions at reflex corners (leg lengths 0.1–4.5 m, seed clearance $\geq 0.5$ m), maximizing seed clearance minus path length. Residual three-seed open components (with minimum rectangular fill $< 0.75$) are resolved via straight ($\leq 12$ m) or paired L-shaped ($\leq 6$ m) continuations of observed wall segments ($\geq 0.6$ m support) subject to whole-component compactness checks.
4. *Protected-seed cell-graph assignment.* Cells containing a single room seed act as immutable protected markers so that large rooms cannot absorb neighboring seed basins. Unlabeled auxiliary cells (e.g., corridor ends or alcoves) are merged into adjacent seeded regions via a minimum spanning forest prioritized by shortest shared interface length, while never merging two distinct seeded regions; any remaining multi-seed cell is split via flat geodesic watershed.

For standardized HSSD [13] training and benchmarking, we start from the 1,505 non-exterior source semantic regions and consolidate adjacent open-plan annotations across wide, unobstructed shared interfaces into 1,366 audited functional regions (983 training and 383 evaluation regions) so that all compared methods share identical region boundaries. Accordingly, all quantitative HSSD region metrics (383 regions for layout evaluation and 362 regions for interior rendering) are evaluated from these fixed shared region boundaries rather than from automatic 2D OCR or partitioning outputs, whereas the 2D image-only partitioner above operates directly on raw 2D house floorplans at inference time without accessing 3D geometry or GT region polygons. After generation, applying the inverse of Eq. (7) maps each generated region directly back to global house coordinates for whole-scene combination without post-hoc boundary registration.

**Layout recombination and D4 augmentation.** To expand training layout diversity on HSSD, we group objects within each source region into frozen architectural shells, fit-sensitive built-in installations, and movable functional furniture groups (e.g., desk-and-chair workstations, dining tables with chairs, and seating around coffee tables) together with their supported tabletop or shelf accessories verified via triangle-ray contact probes. Movable groups are recombined into compatible architectural shells of the same functional room type, preserving relative accessory transforms and filtering candidates for boundary violations, interpenetration, and clearance, supplemented by manual inspection. This yields 1,917 synthesized regions combined with the original training regions for 2,900 training regions in total. Internal validation for coarse flow-matching MSE checkpoint selection uses 48 regions from five training-split scenes spanning diverse floor areas and region counts together with 150 uniformly sampled synthesized regions; because these internal validation samples are drawn from HSSD's official training split and share architectural shells or donor furniture groups with the training set, they are used strictly for per-stage checkpoint selection rather than report-

ing performance. Every training and internal validation region undergoes eight D4 symmetry transformations (four $90^\circ$ rotations with optional horizontal reflection) applied directly to the 3D meshes—with reflected face winding and surface normals corrected prior to fresh voxelization—and identically to the vector floorplans, keeping all eight variants in the same split. Because HSSD's official test split is not publicly released, we reserve its released validation split exclusively for final evaluation; 4 of the 43 scenes could not be downloaded from the upstream host (unrelated to scene complexity), leaving 39 strictly isolated test houses (383 regions) with zero overlap with recombination, D4 augmentation, color-palette statistics, or model selection.

# D. Implementation Details and Evaluation Protocols

**Model initialization and optimization.** We build on TRELLIS.2 [23], using a $16^3$ dense grid for sparse-structure generation and sparse $32^3$ latent grids for shape and material generation at $512^3$ O-Voxel resolution. The sparse-structure, shape, and material VAEs are finetuned on Z-up regional scene data and encoded using posterior means. The three flow-matching Transformers are initialized from the released image-conditioned TRELLIS.2 checkpoints; the pretrained scene-latent input projection $\mathrm{Proj}_z$ is retained and the floorplan projection $\mathrm{Proj}_F$ is zero-initialized, while the pretrained DINO [20] floorplan encoder and CLIP [19] ViT-L/14 text encoder remain frozen. All three flow stages are trained with AdamW [17] using learning rates of $3 \times 10^{-5}$ for the pretrained Transformer backbone and $1 \times 10^{-4}$ for the newly introduced conditioning projections and text adapter, with a 100-step linear warmup followed by a constant schedule, BF16 mixed precision with FP32 master weights, an exponential moving average (EMA) decay of 0.9999, and a global batch size of 64 (63 for material generation due to multi-GPU batch divisibility). During material flow training, clean GT shape latents are perturbed with independent Gaussian noise ($\sigma = 0.2$) to improve robustness to generated geometry at inference. Checkpoints are evaluated every 500 steps and selected independently per stage by validation flow-matching MSE, yielding EMA checkpoints at steps 22,500, 24,500, and 24,500 for sparse structure, shape, and material generation, respectively. A single shared set of weights is used across all region types.

**Dual-condition dropout, CFG, and mesh export.** Following the dual-conditioning strategy of InstructPix2Pix [2, 10], training applies four-state condition dropout that retains both $(\mathbf{C}_F, \mathbf{C}_T)$, text only, floorplan only, or neither condition with probabilities of 85%, 5%, 5%, and 5%, respectively. At inference, we use a 50-step flow-matching Euler sampler [16] per stage with stage seed offsets $(0, 1, 2)$. For latent state $\mathbf{z}_t$ at time $t$, let $v_{00}$, $v_{F0}$, and $v_{FT}$ denote velocity predictions conditioned on neither signal, only $\mathbf{C}_F$, and both $\mathbf{C}_F$ and $\mathbf{C}_T$. Guided velocity predictions are computed as

$$v_{\mathrm{CFG}} = v_{00} + s_F(v_{F0} - v_{00}) + s_T(v_{FT} - v_{F0}), \quad \text{(S1)}$$

with $s_F = 1$ and $s_T = 3$. Test-time textual color palettes specify ceiling, wall, and floor colors sampled from training-set empirical distributions without accessing test-scene appearances. Decoded O-Voxels are exported to textured meshes following the official TRELLIS.2 post-processing pipeline (hole filling, remeshing, decimation to at most $10^6$ faces, and $4096 \times 4096$ lossless PBR texture baking).

**Conditioning and normalization ablation settings.** In Tab. 3, all three conditioning variants share identical VAE weights and latent normalization contracts. *FloorScape w/ CNN* replaces the frozen DINO encoder with a lightweight spatial CNN trained from scratch whose output feature maps directly match the $16 \times 16$ and $32 \times 32$ horizontal latent grids while keeping explicit spatial alignment. *FloorScape w/o alignment* feeds DINO floorplan tokens equipped with the same 2D positional encoding into the backbone's cross-attention interface without fixing horizontal coordinate correspondence. In the living-room ablation (Tab. 3), fixed spatial conditioning improves furniture-footprint Recall from $87.23\%$ to $93.85\%$ and reduces FID from 95.23 to 88.29, while IoU decreases from $67.32\%$ to $55.48\%$. Occupancy outside the annotated footprints can arise from contextual additions, footprint mismatch, or placement errors, and the projection metrics alone cannot distinguish these cases; visual inspection in Figs. 4 and 5 and Figs. S5 and S6 illustrates the corresponding spatial differences and contextual completions.

In Tab. 4, FloorScape uses anisotropic normalization with each region's horizontal bounding-square extent $L_r$ and a fixed vertical range $H = 3.6\,\mathrm{m}$, giving a uniform $11.25\,\mathrm{cm}$ vertical pitch on the $32^3$ latent grid ($7.0\,\mathrm{mm}$ at $512^3$ O-Voxel resolution). The *Isotropic* variant instead centers each region at its metric 3D bounding-box midpoint and scales all three axes uniformly by the longest bounding-box edge $\max(\Delta x_r, \Delta y_r, \Delta z_r)$ (rounded up to the nearest millimeter, without fixing $H = 3.6\,\mathrm{m}$), finetuning both VAEs and flow models under the unchanged architecture. This comparison reflects an inherent resolution–distortion trade-off as horizontal span increases. Under isotropic scaling, wider rooms allocate coarser vertical voxel pitch (e.g., $23.5\,\mathrm{cm}$ vertical latent pitch at a $7.5\,\mathrm{m}$ longest edge, more than $2\times$ coarser than $H = 3.6\,\mathrm{m}$), which can degrade vertical detail on thin structures such as tabletops, chair backs, and wall fixtures; under anisotropic scaling, vertical sampling pitch stays fixed across all room sizes,

Table S4. Summary of evaluated method configurations, training domains, asset sources, conditioning interfaces, and support scope.

| Method | Paradigm | Train Data | Asset Source | Supplied Condition | Support Scope | | | |
|---|---|---|---|---|---|---|---|---|
| | | | | | Liv. | Bed. | Din. | Other |
| ReSpace [3] | Decomp. | 3D-FRONT | Retrieved CAD | Floor boundary + type | ✓ | ✓ | ✓ | – |
| SemLayoutDiff [21] | Decomp. | 3D-FRONT | Retrieved CAD | Floor boundary + type | Shared (one model) | | | |
| MiDiffusion [11] | Decomp. | 3D-FRONT | Retrieved CAD | Floor boundary | ✓ | ✓ | ✓ | – |
| PhyScene [24] | Decomp. | 3D-FRONT | Retrieved CAD | Floor boundary + collision guidance | ✓* | – | – | – |
| DiffuScene [22] | Decomp. | 3D-FRONT | Retrieved CAD | Text | ✓ | ✓ | ✓ | – |
| InSpace [14] | Decomp. | 3D-FRONT | Generated | $360^\circ$ panorama | ✓‡ | – | – | – |
| HouseCrafter [4] | Holistic | 3D-FRONT | Generated | Floorplan | Shared (one model) | | | |
| CC3D [1] | Holistic | 3D-FRONT | Generated | Floorplan | ✓ | ✓* | – | – |
| WorldGrow [15] | Holistic | 3D-FRONT | Generated | Unconditioned | Shared (one model) | | | |
| **FloorScape (Ours)** | **Holistic** | **HSSD** | **Generated** | **Floorplan + text** | **Shared (one model)** | | | |

*Support Scope* distinguishes per-category checkpoints (*Liv.*: living room, *Bed.*: bedroom, *Din.*: dining room; none cover *Other* room types) from a *Shared* checkpoint using one set of weights across room types. *PhyScene's public release provides only the living-room generator (`weights/livingroom/model_134000`); CC3D releases only living-room and bedroom weights. Unavailable type-specific checkpoints are marked with dashes in Tab. 1, and living-room weights serve as the fallback for unsupported types in the pooled *Overall* set. ‡InSpace is evaluated as a qualitative-only living-room reference in Fig. 5.

while the horizontal-to-vertical aspect ratio $L_r/H$ grows with $L_r$, requiring the model to handle non-uniformly stretched proportions. Because both effects intensify with $L_r$, anisotropic gains do not simply scale monotonically with room area (for instance, Tab. 4 shows substantial FID reductions in both medium-sized bedrooms, $45.73 \rightarrow 37.56$, and larger living rooms, $95.03 \rightarrow 88.29$). Within the moderate region sizes produced by partitioning, Tab. 4 shows consistent empirical gains from anisotropic normalization across every room group, primarily in rendering quality (FID, MMD, and CLIP) alongside modest gains in Recall and IoU.

**Baseline configurations.** Table S4 summarizes the eight quantitative baselines, the qualitative reference InSpace [14], and FloorScape (Ours). We evaluate each method using its official codebase and released pretrained weights; retraining the evaluated CAD-retrieval baselines on HSSD would require redefining category mappings across HSSD's 418 native classes and rebuilding external CAD-retrieval pipelines, so we instead evaluate each baseline's released pipeline and complement our HSSD study with the in-domain 3D-FRONT comparison in Sec. A. For CC3D and HouseCrafter, our SVG floorplans and furniture annotations are converted into each method's native semantic layout format in the shared coordinate frame. For the four boundary-conditioned decomposition pipelines, we supply each region's valid floor footprint in the boundary representation supported by its released implementation (floor polygon vertices for ReSpace; floor masks for SemLayoutDiff, MiDiffusion, and PhyScene) and instantiate predicted layouts with their default asset-retrieval pipelines. For DiffuScene, whose released checkpoint is conditioned solely on text prompts without a room-boundary mask interface, we prompt it with the region text prompt and center each generated scene within the target region's valid floor footprint. WorldGrow's released implementation performs unconditioned scene-block synthesis without floorplan input. InSpace [14] is likewise finetuned from the TRELLIS.2 base model, but takes a single $360^\circ$ RGB panorama as input rather than a floorplan; we therefore include it solely as a qualitative reference in Fig. 5 to illustrate generation quality under the same base model.

**Rendering metrics and camera protocol.** We compute FID [9] on 2,048-dimensional Inception-v3 features using double-precision sample covariances, RBF-MMD [8] as $\sqrt{\mathrm{MMD}^2_{\mathrm{biased}}}$ with Gaussian kernel $k(\mathbf{x}, \mathbf{y}) = \exp(-\|\mathbf{x} - \mathbf{y}\|^2/(2\sigma^2))$ and bandwidth $\sigma^2$ set from GT features within each evaluation group, and CLIP similarity [19] as the mean image–text cosine similarity between rendered views and fixed per-region layout captions from a frozen ViT-L/14 encoder (averaging equally over regions and seeds). MMD and CLIP values are scaled by 100.

On HSSD, the living-room, bedroom, and dining-room benchmarks evaluate 1,000 generated scenes per supported method across 12, 59, and 6 unique GT regions (24,000 generated views vs. 288, 1,416, and 144 deduplicated GT views, respectively). The *Overall* rendering benchmark evaluates the 362 regions across 39 test houses that accommodate valid interior camera viewpoints, using 3 seeds per region and a frozen 24-view camera protocol verified to be collision-free across all evaluated methods (retaining 14–24 valid views for cramped regions), which yields 25,962 generated images per method against 8,654 unique GT images; the remaining 21 cramped spaces (e.g., narrow closets) cannot accommodate unobstructed interior cameras

and are evaluated only in the 383-region top-down layout benchmark. Differences in reference-set size and room-type composition—including finite-sample bias in sample-covariance FID [5]—confound cross-group FID comparisons; accordingly, *Overall* FID is numerically lower than single-type FIDs and should not be interpreted as ranking room-type difficulty. All mesh methods are rendered in Blender Cycles at $512 \times 384$ resolution (32 samples, exposure $-1.25$) using original face normals, while CC3D replays identical camera rays in its native radiance field.

**Layout consistency protocol.** For layout evaluation (Tab. 2), exported 3D scene meshes within height band $[0.2, 1.5]$ m above each region's floor anchor are orthographically projected onto a $512 \times 512$ grid in the shared Z-up frame without morphological dilation or hole filling. Area Recall ($|P \cap R|/|R|$) and IoU ($|P \cap R|/|P \cup R|$) are computed per sample and macro-averaged over samples with nonempty reference masks $R$ (assigning 0 to empty predictions on nonempty references). The *Overall* layout set spans all 383 test regions $\times$ 3 seeds (1,149 requests, of which 603 have nonempty annotated furniture masks). For FloorScape and the GT-mesh control, $R$ is the input SVG furniture mask (excluding wall-mounted TVs). For HouseCrafter and CC3D, Tab. 2 uses each method's converted input furniture boxes as $R$ (including CC3D's category mapping and 20-slot limit); evaluated uniformly against the raw SVG mask, their living-room Recall / IoU drop slightly from $60.05\%/21.01\%$ to $58.88\%/17.55\%$ (HouseCrafter) and from $80.66\%/24.49\%$ to $79.75\%/19.85\%$ (CC3D), while FloorScape remains $93.85\%/55.48\%$. For decomposition-based methods, which in our evaluation receive only region boundaries and/or room-type prompts without external furniture anchors and generate their own object layouts, $R$ is the projection of each method's own intermediate predicted 3D bounding boxes in $[0.2, 1.5]$ m (or furniture classes 2–33 of SemLayoutDiff's predicted 2D semantic map, with 990 nonempty cases and 1,000 for the remaining four methods), measuring layout-to-geometry realization consistency rather than adherence to a shared input floorplan.

## E. Additional Qualitative Results and Limitations

**Additional qualitative results.** To complement the living-room comparison in Fig. 5, Figs. S5 and S6 present additional qualitative comparisons on held-out HSSD validation regions spanning both core residential rooms (living room, dining room, and bedroom) and diverse functional spaces (kitchen, office, and bathroom). Each scene is displayed in a two-row $5 + 5$ layout: the top row pairs the input floorplan $F_r$ with matched interior renderings and ceiling-removed orthographic top-down views of GT and FloorScape (Ours), followed in the bottom row by orthographic top-down views of five competing baselines. Across all six evaluated region types, the same shared set of FloorScape weights generates function-appropriate furnishings and contextual details (rugs, wall art, tabletop props, kitchen cabinetry and appliances, office desks, and bathroom fixtures) while preserving the architectural shell and specified anchors in the displayed examples. By contrast, under our boundary-only evaluation setup, decomposition-based retrieval pipelines (†) generate their own layouts without external furniture anchors, omit doors and architectural textures, and exhibit object-wall or object-object interpenetrations in the shown examples (particularly for per-category 3D-FRONT checkpoints that must fall back to living-room weights on non-core room types), while our reproduction of HouseCrafter exhibits severe mesh fragmentation.

**Limitations.** FloorScape exhibits several limitations that suggest directions for future work. First, because regions are generated independently after partitioning and coordinated softly via shared textual color palettes, adjacent open-plan regions can still exhibit subtle variations in wood grain, wall shade, or trim style across shared boundaries. Second, for unusually elongated regions such as long narrow corridors, bounding-square horizontal normalization $L_r$ reduces the effective horizontal voxel density along the narrow dimension. Third, because scene geometry and contextual objects are synthesized jointly as a unified 3D surface mesh rather than articulated individual CAD instances, downstream applications requiring object-level physical manipulation require an additional 3D instance segmentation or part-decomposition step.

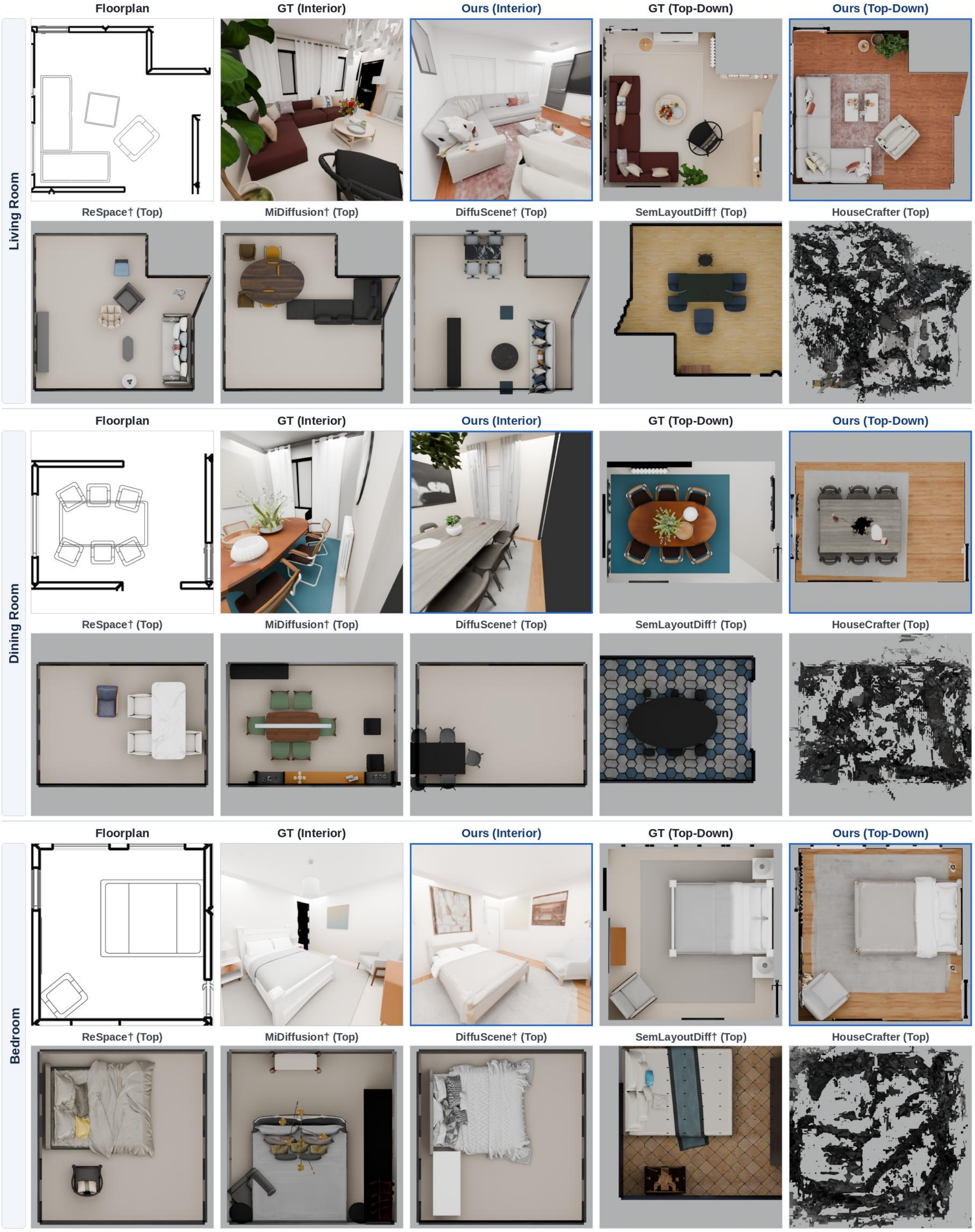


Figure S5. Additional qualitative comparisons on held-out HSSD core residential regions (living room, dining room, and bedroom; none overlapping Fig. 5). Each scene uses a $5 + 5$ layout: the top row shows the input floorplan, matched interior views, and orthographic top-down cutaways for GT and FloorScape (Ours); the bottom row continues with contiguous orthographic top-down cutaways for five baselines († denotes decomposition-based 3D-FUTURE CAD retrieval).

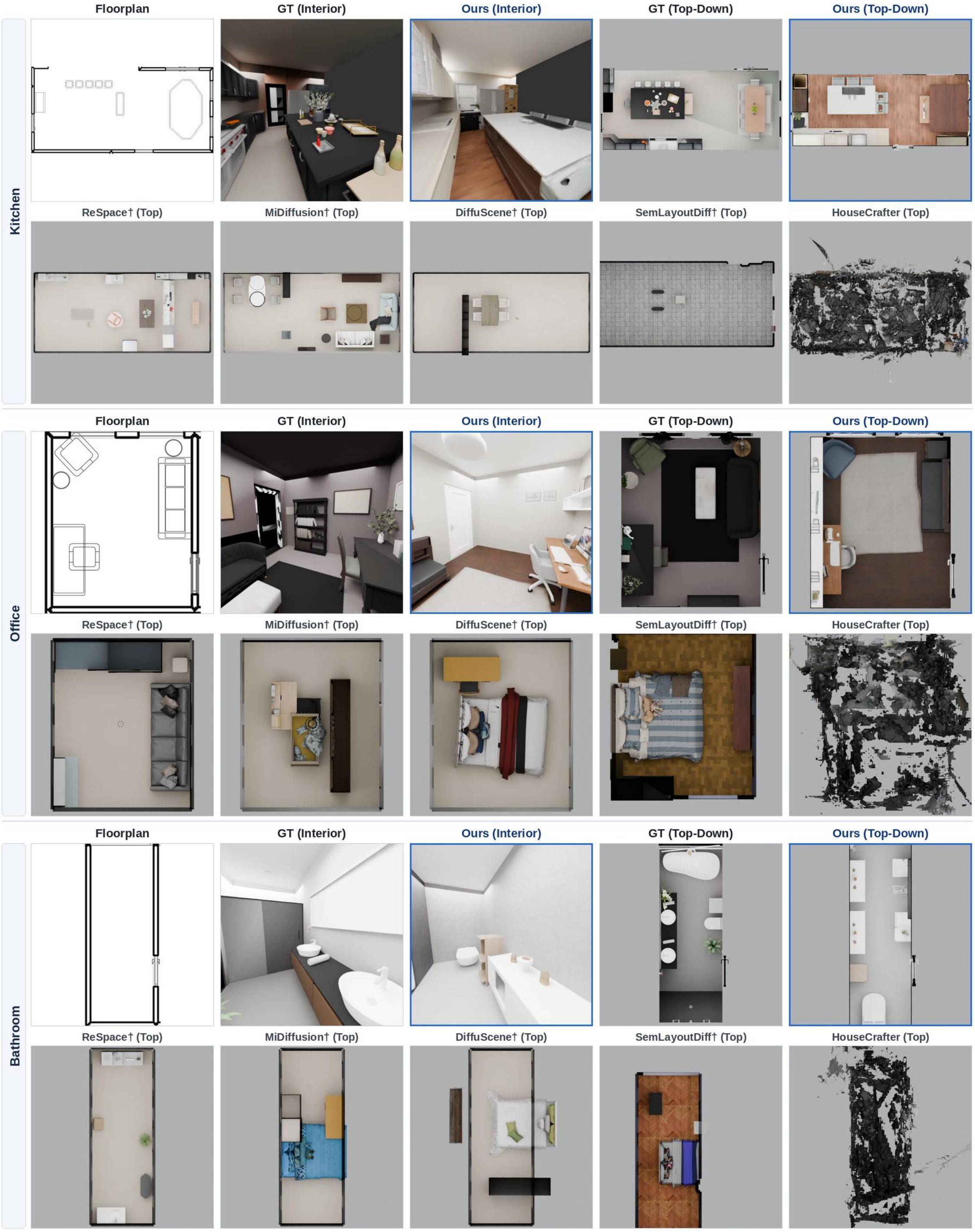


Figure S6. Additional qualitative comparisons on diverse non-core HSSD functional regions (kitchen, office, and bathroom) using the same $5 + 5$ layout as Fig. S5. The same shared set of FloorScape weights produces function-appropriate interiors across these wet areas and workspaces while adhering to the input floorplans; for the kitchen and bathroom examples, training-set non-white wall palettes (*gray wall / brown floor* and *gray wall / gray floor*) are supplied to clearly separate white cabinetry and sanitary fixtures from surrounding walls.


\end{document}